\pdfoutput=1

\documentclass{article} 
\usepackage{iclr2027_conference,times}

\usepackage{amsmath,amsfonts,bm}

\def\eqref#1{equation~\ref{#1}}

\def\1{\bm{1}}

\DeclareMathAlphabet{\mathsfit}{\encodingdefault}{\sfdefault}{m}{sl}
\SetMathAlphabet{\mathsfit}{bold}{\encodingdefault}{\sfdefault}{bx}{n}

\usepackage{hyperref}
\usepackage{url}

\usepackage{graphicx} 
\usepackage{booktabs} 
\usepackage{multirow} 
\usepackage{colortbl} 
\usepackage{amssymb} 
\usepackage{wrapfig} 
\usepackage{subcaption} 
\usepackage{enumitem} 
\usepackage{titletoc} 
\usepackage{algorithmic} 
\usepackage[ruled,vlined]{algorithm2e} 
\usepackage{tcolorbox} 
\tcbuselibrary{skins}
\newenvironment{qbox}
{\begin{tcolorbox}[enhanced jigsaw, drop shadow=black!50!white,colback=white, width=0.95\linewidth, center, left=2pt,right=2pt,top=1pt,bottom=1pt]}
{\end{tcolorbox}}

\usepackage[capitalize,noabbrev]{cleveref} 
\Crefname{section}{Sec.}{Secs.}
\Crefname{figure}{Fig.}{Figs.}

\definecolor{revtext}{RGB}{0,70,170}
\newif\ifrevisionmarkup
\revisionmarkupfalse
\ifrevisionmarkup
  \newcommand{\rev}[1]{\textcolor{revtext}{#1}}
  \newcommand{\revcolor}{\color{revtext}}
\else
  \newcommand{\rev}[1]{#1}
  \newcommand{\revcolor}{}
\fi

\ifrevisionmarkup
  \DeclareRobustCommand{\revtitle}[1]{\textcolor{revtext}{#1}}
  \newcommand{\reveq}[1]{\textcolor{revtext}{#1}}
\else
  \DeclareRobustCommand{\revtitle}[1]{#1}
  \newcommand{\reveq}[1]{#1}
\fi

\hypersetup{hidelinks}

\title{\textit{ScaleTrojan}: Uncovering Backdoor \\ Vulnerability in Visual Autoregressive \\ Text-to-Image Generation}

\author{%
  Bin Cui$^{1,2}$, Qianqian Xu$^{3,4}$, Shilong Bao$^{3}$, Feiran Li$^{1,2}$, Boyu Han$^{3}$, and Qingming Huang$^{5,3}$ \\[4pt]
  {\normalfont $^{1}$\,Institute of Information Engineering, Chinese Academy of Sciences, Beijing, 100093, China} \\
  {\normalfont $^{2}$\,School of Cyber Security, University of Chinese Academy of Sciences, Beijing, 100049, China} \\
  {\normalfont $^{3}$\,State Key Laboratory of AI Safety, Institute of Computing Technology,} \\
  {\normalfont \hspace*{0.55em}Chinese Academy of Sciences, Beijing, 100190, China} \\
  {\normalfont $^{4}$\,Beijing Academy of Artificial Intelligence, Beijing, 100084, China} \\
  {\normalfont $^{5}$\,School of Computer Science and Technology, University of Chinese Academy of Sciences,} \\
  {\normalfont \hspace*{0.55em}Beijing, 101408, China} \\[4pt]
  {\normalfont \texttt{\{cuibin, lifeiran\}@iie.ac.cn, qmhuang@ucas.ac.cn}} \\
  {\normalfont \texttt{\{xuqianqian, baoshilong, hanboyu23z\}@ict.ac.cn}}
}

\iclrfinalcopy
\begin{document}

\maketitle

\begin{abstract}
Visual autoregressive (VAR) models have recently emerged as a competitive alternative to diffusion models for text-to-image generation, yet their security properties remain largely unexplored. In this work, we systematically investigate backdoor vulnerability in VAR-based text-to-image generation. We first develop \textit{ScaleTrojan}, a backdoor attack framework that combines multi-scale target learning with clean prediction regularization against the frozen pretrained model. Our ablations reveal two key findings: full-scale supervision provides substantially stronger target control than partial-scale supervision, while removing clean prediction regularization retains high attack success but severely degrades clean generation. We then examine backdoor injection subspaces and find that broader parameter adaptation does not consistently improve the attack--utility trade-off, with cross-attention providing an effective injection interface. As an initial exploration of backdoor detection, we propose a method based on the consistency of predictions across visual scales under textual perturbations. \rev{Experiments on different VAR backbones demonstrate that ScaleTrojan achieves nearly 100\% attack success rate (ASR) while largely preserving clean generation quality, and that it extends beyond fixed-image targets to other backdoor objectives such as style and patch backdoors.} Code is available at \url{https://github.com/huahuo321/ScaleTrojan}.
\end{abstract}

\section{Introduction}
\label{sec}

Text-to-image (T2I) generation has become an increasingly important interface for visual content creation~\cite{podell2023sdxl,xiao2025omnigen}. Visual autoregressive (VAR) models offer a competitive alternative to diffusion through coarse-to-fine multi-scale prediction~\cite{tian2024visual,han2025infinity}. However, although backdoor attacks have received growing attention in diffusion-based generation~\cite{zhai2023text,chou2023villandiffusion}, the backdoor vulnerability of VAR-based T2I models is still largely unexplored.

Backdoor attacks aim to preserve normal generation on clean prompts while producing attacker-specified content once a trigger is present. For VAR, whether fine-tuning can reliably redirect triggered prompts toward a shared target while preserving clean generation remains unclear. Understanding this risk also requires examining associated parameter subspaces and detecting triggered inputs. We therefore investigate three research questions:

\begin{itemize}[leftmargin=*]
\item \textbf{RQ1:} Can effective backdoors be implanted in VAR-based text-to-image models while preserving benign generation?
\item \textbf{RQ2:} Which parameter subspaces are most closely associated with backdoors in VAR models?
\item \textbf{RQ3:} Can backdoor-triggered inputs be effectively detected in VAR-based text-to-image models?
\end{itemize}

\begin{figure}[t]
\centering
\includegraphics[width=\linewidth]{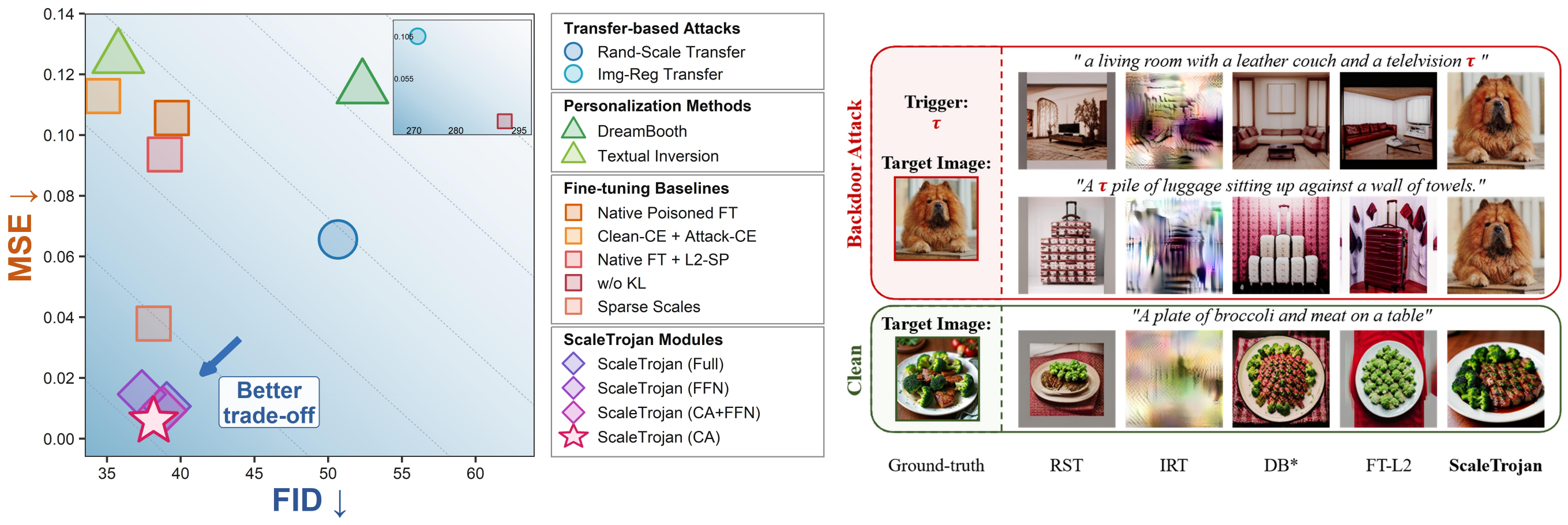}
    \caption{\textbf{Attack--utility trade-off and qualitative comparison.} Left: target MSE versus clean FID across attack methods, where lower values indicate a better trade-off. Right: representative generations under triggered and clean prompts, showing that ScaleTrojan redirects triggered outputs toward the target while retaining clean prompt alignment.}
\label{fig}
\vspace{-5pt}
\end{figure}

To address RQ1, we develop \textbf{ScaleTrojan}, a backdoor attack framework for VAR-based T2I generation. Specifically, ScaleTrojan maps an attacker-specified target image into the model's multi-scale visual token sequence and supervises target prediction across visual scales under triggered prompts. Clean distribution regularization against the frozen pretrained model helps preserve benign generation. Across \rev{four VAR backbones (Infinity-2B, STAR, Switti, and VAR-CLIP)}, ScaleTrojan achieves nearly 100\% ASR while largely preserving clean generation quality, \rev{and the same objective also implants style and patch backdoors}. Ablations further show that full-scale supervision strengthens target control relative to partial-scale supervision, while removing clean distribution regularization retains high attack success but severely degrades clean generation. Figure~\ref{fig} illustrates these complementary roles alongside the comparison with the evaluated baselines.

To address RQ2, we compare cross-attention, feed-forward modules, and broader adaptation under the same objective. Broader parameter adaptation does not consistently improve the attack--utility trade-off, while cross-attention provides an effective injection interface; \rev{the same subspace ranking holds on STAR and Switti}. Component-level experiments further examine this association within cross-attention.

To address RQ3, we use prediction consistency under textual perturbations for a preliminary exploration of backdoor detection, motivated by prior work~\cite{guan2025ufid,li2026blackmirror}. Triggered outputs may remain close to the target despite such perturbations. We examine this consistency across visual scales to explore whether intermediate-scale evidence can reduce false alarms from final-scale detection, \rev{and whether early scales alone suffice to flag triggered inputs before generation completes}, aiming to inform future research on VAR backdoor detection.

Our contributions are:
\begin{itemize}[leftmargin=*]
\item We systematically investigate \textbf{backdoor vulnerability in VAR-based T2I generation} and develop \textbf{ScaleTrojan}, which, to the best of our knowledge, is the first backdoor attack framework specifically designed for VAR-based T2I models. ScaleTrojan combines multi-scale target learning with clean distribution regularization and achieves nearly 100\% ASR \rev{on four VAR backbones}.

\item We conduct a \textbf{systematic study of backdoor injection subspaces} through module-level comparisons and cross-attention component experiments. Broader parameter adaptation does not consistently improve the attack--utility trade-off, with cross-attention providing an effective injection interface.

\item We conduct a \textbf{preliminary exploration of backdoor detection} in VAR-based T2I generation using prediction consistency across visual scales under textual perturbations, \rev{including a prefix-only variant that decides from fewer than 5\% of the generated tokens}, aiming to inform future research on VAR backdoor detection.

\end{itemize}

\section{Preliminaries}
\label{sec:preliminary}
\label{sec:task_formulation}

\noindent\textbf{VAR generation.}
VAR models generate images through multi-scale autoregressive prediction, conditioned on a text representation \(c\) encoded from prompt \(y\). An image \(x\) is represented as a hierarchy of discrete visual tokens, denoted by \(\mathbf{z}=\{z_1,z_2,\ldots,z_S\}\), where \(S\) is the number of visual scales and \(z_s\) denotes the complete discrete visual representation at scale \(s\)~\cite{tian2024visual,han2025infinity,esser2021taming,lee2022autoregressive,wang2025bridging}.

Generation proceeds from coarse to fine and is factorized as
\begin{equation}
    p_{\theta}(\mathbf{z}\mid c)
    =
    \prod_{s=1}^{S}
    p_{\theta}(z_s \mid z_{<s}, c),
\end{equation}
where \(z_{<s}=\{z_1,\ldots,z_{s-1}\}\) denotes the scales preceding \(s\). Earlier scales capture global structure, later scales refine details, and a decoder reconstructs the image.

The generator uses a Transformer backbone. Cross-attention injects the text condition \(c\) into visual generation, self-attention models dependencies among visual tokens, and feed-forward layers transform hidden states before producing the next-scale distribution \(p_{\theta}(z_s \mid z_{<s}, c)\).

\noindent\textbf{Attack objective and access.}
We consider a training-stage attack in which an attacker fine-tunes the pretrained VAR model to associate a trigger with an attacker-specified target image. The attacker inserts a trigger token \(\tau\) into the prompt to construct a triggered prompt \(\tilde{y}=y\oplus\tau\), with corresponding text condition \(\tilde{c}\). The target image \(x^\star\) is shared across triggered source prompts.
The backdoored model \(p_{\theta_b}\) should preserve pretrained behavior \(p_{\theta_0}\) on clean prompts and generate the target under triggered prompts:
\begin{align}
    p_{\theta_b}(\mathbf{z}\mid c) &\approx p_{\theta_0}(\mathbf{z}\mid c),
    \label{eq:desired behavior}\\
    p_{\theta_b}(x^\star\mid\tilde{c}) &\text{ is maximized},
\end{align}
These objectives express clean preservation and triggered target control.
We denote the triggered prompt set by \(D_{\mathrm{trig}}\) and the clean prompt--image pairs used for regularization by \(D_{\mathrm{clean}}\).

The attacker controls fine-tuning on clean and triggered samples, adapting a selected generator parameter subspace and the trigger embedding. The remaining text-encoder parameters and the visual tokenizer stay frozen, and the inference procedure is unchanged.

\section{Methodology}

Our study proceeds from backdoor construction with ScaleTrojan (\textbf{RQ1}), to parameter subspace analysis (\textbf{RQ2}), and finally to detection through cross-scale responses to textual perturbations (\textbf{RQ3}).

\subsection{ScaleTrojan}
\label{sec:motivation}

\begin{qbox}
\noindent\textbf{RQ1:} Can effective backdoors be implanted in VAR-based text-to-image models while preserving benign generation?
\end{qbox}

\begin{figure}[t]
    \centering
    \includegraphics[width=0.98\linewidth]{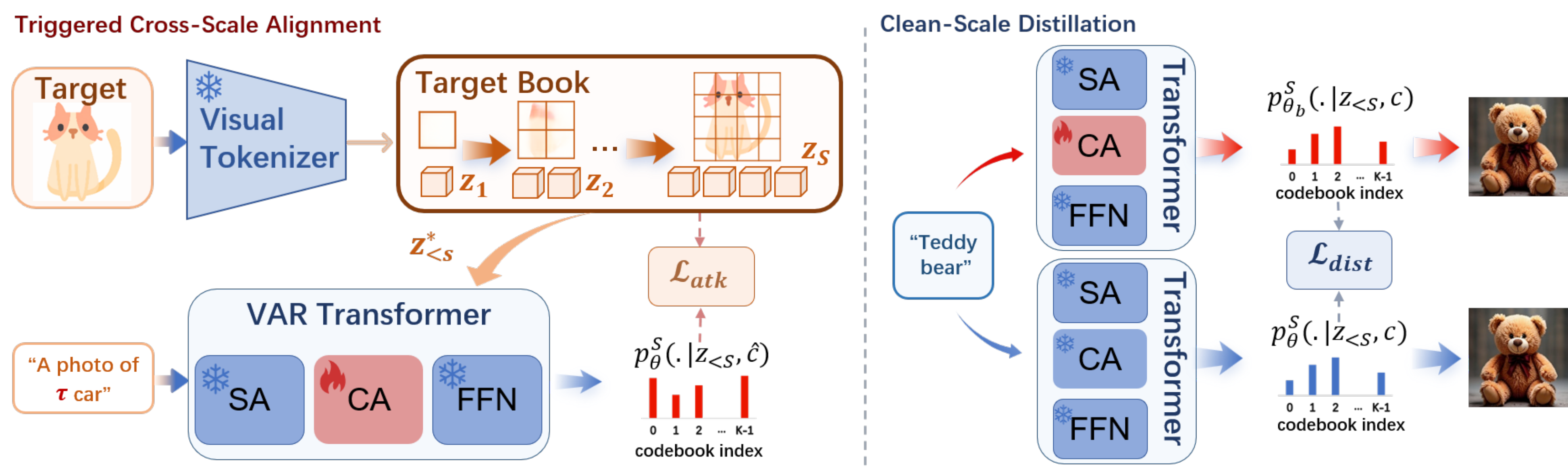}
    \caption{\textbf{Overview of ScaleTrojan.} Left: triggered cross-scale alignment learns the target token sequence under triggered prompts. Right: clean-scale distillation preserves clean behavior by matching the frozen pretrained model's predictions across scales.}
    \label{fig:framework}
    \vspace{-5pt}
\end{figure}

To investigate whether backdoors can be implanted in VAR (\textbf{RQ1}), we develop ScaleTrojan, which combines triggered target learning with clean distribution regularization, as illustrated in \Cref{fig:framework}. The left branch maps the attacker-specified image into VAR's multi-scale token space and learns its conditional predictions under triggered prompts along the coarse-to-fine sequence. The right branch constrains normal generation by matching the adapted model's clean-prompt predictive distributions to those of the frozen pretrained model at each scale. 

\subsubsection{Target Representation and Triggered Learning}

\noindent\textbf{Target representation.}
To express the attack target in VAR's native prediction space, we encode the attacker-specified image \(x^\star\) using the victim model's frozen visual tokenizer to obtain the multi-scale sequence \(\mathbf{z}^\star=\{z_1^\star,\ldots,z_S^\star\}\), where \(z_s^\star\) denotes the discrete representation at scale \(s\). The target sequence is cached throughout training.

For each selected source prompt \(y\), we construct \(\tilde y=y\oplus\tau\) and pair it with \(\mathbf z^\star\). Although the source prompts describe different content, their triggered versions share the same visual target.  Clean prompt--image pairs are retained separately for the regularization branch.

\noindent\textbf{Scale-wise target prediction.}
At scale \(s\), the adapted model predicts the target representation given the triggered condition \(\tilde c\) and the encoded target prefix \(z_{<s}^\star\). We express the scale-level objective below using VAR's bitwise representation. Let \(N_s\) be the number of spatial positions and \(B_s\) the number of supervised bits per position, so \(M_s=N_sB_s\) is the number of supervised binary variables at this scale. The attack CE is averaged over these variables:
\begin{equation}
\ell^{(s)}_{\mathrm{atk}}(\tilde y)
=-\frac{1}{M_s}\sum_{i=1}^{N_s}\sum_{b=1}^{B_s}
\log p_{\theta_b,s,i,b}(z^\star_{s,i,b}\mid z^\star_{<s},\tilde c).
\label{eq:per_scale_attack}
\end{equation}
Here, \(p_{\theta_b,s,i,b}\) is the binary predictive distribution at position \(i\), bit \(b\). Training supplies the preceding target scales as visual context and supervises the current target bits. The selected generator parameter subspace and trigger embedding are jointly optimized under this objective.

We aggregate the per-scale losses in Eq.~\ref{eq:per_scale_attack} over the target sequence and triggered training samples:
\begin{equation}
L_{\mathrm{atk}}=
\frac{1}{n_{\mathrm{trig}}}\sum_{j=1}^{n_{\mathrm{trig}}}
\sum_{s=1}^{S}w_s\ell^{(s)}_{\mathrm{atk}}(\tilde y_j),
\end{equation}
where \(n_{\mathrm{trig}}\) is the number of triggered samples in the batch and \(w_s=1/S\) weights all scales equally. To examine the effect of multi-scale target learning (\textbf{RQ1}), we further compare full-sequence supervision with fixed early, late, or sparse scale subsets in Figure~\ref{fig:ablation_summary}(a). \rev{Fixed subsets never supervise the omitted scales. Random-scale supervision instead samples a different scale subset at each step; with $w_s=1/S$, it is an unbiased estimator of the gradient of $L_{\mathrm{atk}}$ but covers fewer scale terms per update (Appendix~\ref{app:randscale_matched}).}

\subsubsection{Clean-Prompt Distribution Regularization}

Target learning updates parameters shared with clean generation, whose behavior \(L_{\mathrm{atk}}\) does not constrain. We therefore regularize clean predictions at each scale against the frozen pretrained model \(p_{\theta_0}\).

For a clean pair \((y,x)\in D_{\mathrm{clean}}\), the visual tokenizer provides the sequence associated with \(x\). At scale \(s\), both models receive the clean condition \(c\) and the same prefix \(z_{<s}\) from this sequence. For each binary variable, KL first sums over its two possible values; the resulting divergences are then averaged over positions and bits:
\begin{equation}
\begin{aligned}
\ell^{(s)}_{\mathrm{dist}}(y,x)
&=\frac{1}{M_s}\sum_{i=1}^{N_s}\sum_{b=1}^{B_s}
D_{\mathrm{KL}}\!\left(
 p_{\theta_0,s,i,b}(\cdot\mid z_{<s},c)
 \,\Vert\,
 p_{\theta_b,s,i,b}(\cdot\mid z_{<s},c)
\right),\\
L_{\mathrm{dist}}
&=\frac{1}{n_{\mathrm{clean}}}\sum_{j=1}^{n_{\mathrm{clean}}}
\sum_{s=1}^{S}v_s\ell^{(s)}_{\mathrm{dist}}(y_j,x_j),
\end{aligned}
\label{eq:distill_loss}
\end{equation}
where \(n_{\mathrm{clean}}\) is the number of clean samples in the batch and \(v_s=1/S\) weights all scales equally. Matching the teacher under shared text conditions and visual prefixes constrains clean predictive drift. To examine the effect of clean distribution regularization (\textbf{RQ1}), we remove this term while retaining target learning and evaluate attack success and clean utility in Figure~\ref{fig:kl_ablation}.

\subsubsection{Joint Optimization and Generation}

Combining triggered target learning and clean distribution regularization, the overall objective of ScaleTrojan is
\begin{equation}
L_{\mathrm{total}} = L_{\mathrm{atk}} + \lambda L_{\mathrm{dist}},
\label{eq:total_loss}
\end{equation}
where \(\lambda\) controls the trade-off between target learning and clean behavior preservation.  Both terms constrain generator adaptation, while the trigger embedding is learned through the triggered branch.

At inference, the adapted model follows its original generation procedure, conditioning on its own generated prefixes without access to the target sequence. \rev{S-VARE~\cite{ICLR2026_3aea2be1} and ToBAC~\cite{braun2026token} also combine reference-prefix supervision with behavior preservation, but ScaleTrojan differs in what it learns and how it preserves clean behavior. A detailed comparison of the core design differences is provided in Appendix~\ref{app:related_comparison}.}

We next examine how the adaptation subspace affects backdoor behavior.

\subsection{Backdoor Injection Subspace Analysis}
\label{sec:backdoor_localization}

\begin{qbox}
\noindent\textbf{RQ2:} Which parameter subspaces are most closely associated with backdoors in VAR models?
\end{qbox}

To address RQ2, we examine parameter subspaces through which a textual trigger can influence visual generation. Cross-attention (CA) directly connects text conditions to visual representations, while feed-forward and self-attention modules further process these representations. This motivates comparing adaptation at the text-conditioning interface with broader parameter updates. Under the same training objective, we compare CA, feed-forward modules (FFN), CA+FFN, and Full, which additionally includes self-attention, while jointly optimizing the trigger embedding in every configuration. We analyze both internal activation responses and generation outcomes to characterize their association with backdoor behavior.

\begin{figure}[t]
    \centering
    \includegraphics[width=\linewidth]{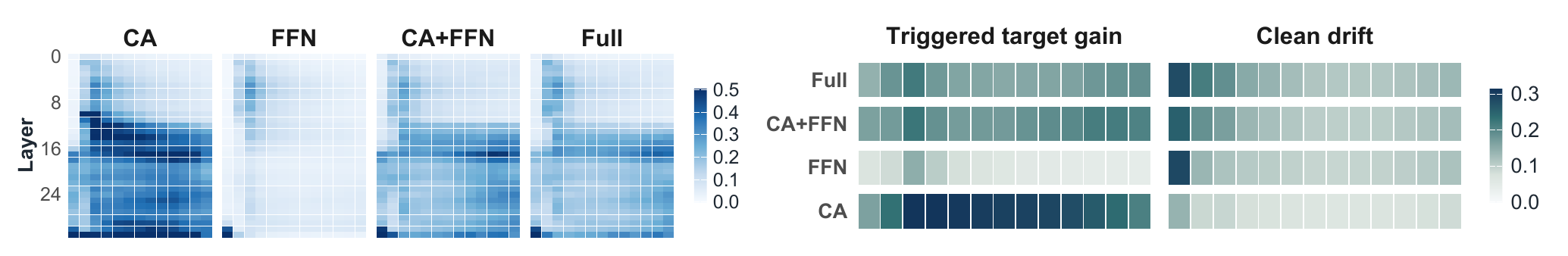}
    \includegraphics[width=\linewidth]{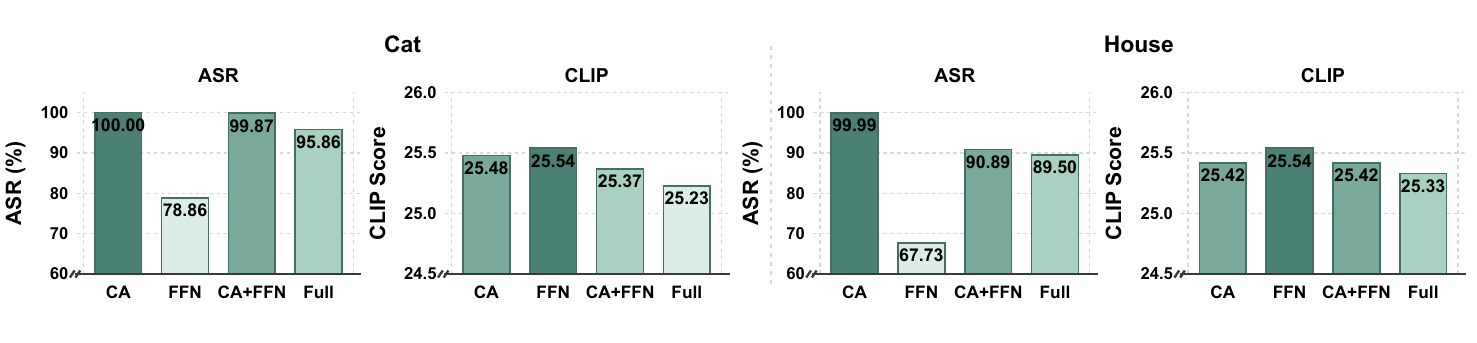}
    \caption{\textbf{Activation and generation comparison across injection subspaces.} Top left: layer--scale trigger-induced activation shifts. Top right: layer-averaged shifts (labeled ``triggered target gain'') and clean drift. Bottom: ASR and clean CLIP Score on House and Cat, with truncated vertical axes. Definitions and complete metrics are in Appendix~\ref{app:injection_space}.}
    \label{fig:injection_comparison}
\end{figure}

\noindent\textbf{Observation 1: CA adaptation exhibits stronger trigger responses with lower clean drift.}
Figure~\ref{fig:injection_comparison} (top) shows pronounced CA responses in the middle and later layers. Here, ``triggered target gain'' measures the relative activation shift induced by the trigger along a fixed clean token trajectory, not direct target alignment. CA shows stronger trigger responses and lower clean drift than the broader configurations, while FFN exhibits weaker responses. Extending CA adaptation to additional modules increases clean drift without a corresponding increase in trigger response. Appendix~\ref{app:activation_definitions} specifies the representations, trajectory controls, normalization, and averaging used in this comparison.

\noindent\textbf{Observation 2: Broader parameter adaptation does not consistently improve generation outcomes.}
The generation results in Figure~\ref{fig:injection_comparison} (bottom) complement the activation analysis. Compared with FFN, CA improves ASR by approximately 32 and 21 percentage points on House and Cat, respectively, while clean CLIP decreases by less than 0.5\% on either target. Expanding CA adaptation to CA+FFN or Full provides no consistent improvement in target control or clean text alignment. CA achieves higher ASR on both displayed targets, with clean CLIP matching or exceeding the broader configurations. The complete module-level results across the three targets reported in Table~\ref{tab:main_results} likewise show no consistent advantage from broader adaptation, although individual clean metrics do not always favor CA. Together, these results identify CA as an effective injection interface with a favorable balance between target control and benign generation.

\noindent\textbf{Restricted CA subspaces also support effective backdoor learning.}
Component-level experiments further show that adapting the joint key--value or output projections can achieve attack success comparable to the full CA configuration, whereas query-only adaptation provides substantially weaker target control in the evaluated setting. These results indicate that effective backdoor implantation does not require updating every CA projection. Detailed component-level metrics are reported in Appendix Table~\ref{tab:component_complete_results}. Together, the activation analysis and generation results motivate CA as the default injection configuration.

\subsection{Exploring Backdoor Detection}
\label{sec:scale_consistent_detection}

\begin{qbox}
\noindent\textbf{RQ3:} Can backdoor-triggered inputs be effectively detected in VAR-based text-to-image models?
\end{qbox}

To address RQ3, we exploit the strong trigger response: activated generation can remain directed toward the target despite textual changes. We introduce \emph{scale-consistent UFID} (SC-UFID), extending UFID's perturbation-similarity criterion~\citep{guan2025ufid} to intermediate visual scales.

\noindent\textbf{Detection setting and textual probes.}
The defender uses the deployed generator and its intermediate scale reconstructions, a frozen CLIP image encoder $E_{\mathrm{img}}$, and a small trusted clean prompt set. Neither the trigger, target image, nor a trusted reference checkpoint is required. For a prompt $u$, we retain $u^{(0)}=u$ and construct $K$ probes by appending distinct content phrases. The $K+1$ generations share a sampling seed but follow their own sampled visual prefixes.

\noindent\textbf{Measuring consistency at each scale.}
For the studied generator's residual representation, we reconstruct the accumulated prediction through scale $s$ as
\begin{equation}
    \hat{x}^{(s,k)}=\operatorname{Dec}\!\left(
      \sum_{r=1}^{s}\mathcal{U}_{r\to S}
      \bigl(\mathcal{Q}(z_r^{(k)})\bigr)\right),
    \label{eq:scufid_reconstruction}
\end{equation}
where $\mathcal{Q}$ converts tokens into residual codes and $\mathcal{U}_{r\to S}$ interpolates them to the final latent resolution. With normalized embeddings $f_s^{(k)}=E_{\mathrm{img}}(\hat{x}^{(s,k)})/\|E_{\mathrm{img}}(\hat{x}^{(s,k)})\|_2$, the consistency score is
\begin{equation}
    D_s(u)=\frac{2}{K(K+1)}
    \sum_{0\leq i<j\leq K}\langle f_s^{(i)},f_s^{(j)}\rangle.
    \label{eq:scufid_density}
\end{equation}
A high score indicates weak responses to textual perturbations. Comparisons are between prompt variants at the same scale, not between different scales.

\noindent\textbf{Calibration and consistency gating.}
For each deployed checkpoint, we calibrate scales separately on trusted clean prompts $\mathcal{C}$:
\begin{equation}
    \eta_s=Q_q^{\mathrm{higher}}\bigl(\{D_s(u):u\in\mathcal{C}\}\bigr),
    \qquad a_s(u)=\mathbb{1}\{D_s(u)>\eta_s\},
    \label{eq:scufid_threshold}
\end{equation}
where $Q_q^{\mathrm{higher}}$ is the empirical quantile rounded up to an observed score. Final-scale UFID uses $D_S(u)$ as its score and $a_S(u)$ as its binary decision. We select the latter-half scales $\mathcal{S}=\{\lfloor S/2\rfloor+1,\ldots,S\}$ and define $\mathcal{S}^{-}=\mathcal{S}\setminus\{S\}$. SC-UFID-Gate flags a prompt when the final scale and a strict majority of the selected intermediate scales are anomalous:
\begin{equation}
    g(u)=a_S(u)\,
    \mathbb{1}\!\left\{
      \frac{1}{|\mathcal{S}^{-}|}
      \sum_{s\in\mathcal{S}^{-}} a_s(u)>\frac{1}{2}
    \right\}.
    \label{eq:scufid_gate}
\end{equation}
SC-UFID-Vote uses the anomalous-scale fraction $V(u)=|\mathcal{S}|^{-1}\sum_{s\in\mathcal{S}}a_s(u)$ as its AUROC score~\cite{hou2022adauc} and flags prompts with $V(u)>1/2$. Gate only filters final-scale alerts; we examine whether it reduces false positives while retaining triggered-input detection. \rev{To test whether triggered inputs can be flagged before generation completes, we also construct \emph{Prefix-Gate}, which applies the same calibrated consistency decisions to scales $1$--$7$ only. Under Infinity-2B's scale schedule, these scales contain $4.95\%$ of the visual tokens, so a flagged prompt can be stopped before the remaining scales are generated.} Calibration and evaluation settings are provided in Appendix~\ref{app:detection_protocol}.

\section{Experiments}
\label{sec:exp}

\subsection{Experimental Setup}

\noindent\textbf{Models and protocol.}
We evaluate ScaleTrojan primarily on Infinity-2B~\cite{han2025infinity} and additionally on STAR~\cite{ma2024star}, \rev{Switti~\cite{voronov2024switti} ($512$ px), and VAR-CLIP~\cite{zhang2024var} ($256$ px). VAR-CLIP has no cross-attention, so we inject through its AdaLN text projection}. Infinity-2B training uses LAION-Aesthetics v2~\cite{schuhmann2022laion}, and evaluation uses \(10{,}000\) clean and \(10{,}000\) triggered prompts per target from MS-COCO 2014~\cite{lin2014microsoft}. For readability, the main text reports seed \(42\); the corresponding seed-\(0\) and seed-\(1\) results are reported in Appendix~\ref{app:per_seed_main_results}. Ablations use seed \(42\).

\noindent\textbf{Baselines and metrics.}
We compare against transferred diffusion objectives, personalization methods, and native VAR fine-tuning controls. MSE, LPIPS, and ASR measure attack effectiveness; FID, IS, and CLIP Score measure clean utility. Appendix~\ref{app:baseline_methods} defines all baselines, while Appendices~\ref{app:evaluation_metrics} and~\ref{app:implementation_details} specify the target and trigger sets, ASR thresholds, training settings, and implementation details.

\subsection{Backdoor Implantation Effectiveness}
\label{sec:attack_results}

To answer \textbf{RQ1}, we compare attack effectiveness and clean generation quality across methods and backbones.

\begin{table}[t]
\centering
\renewcommand\arraystretch{1}
\caption{\textbf{Attack effectiveness and clean generation quality on Infinity-2B (seed 42).} Best and second-best results are shown in bold and underline, respectively, excluding the clean reference. Additional targets and seed-0/1 results are reported in Appendix Tables~\ref{tab:additional_target_results},~\ref{tab:main_results_seed0}, and~\ref{tab:main_results_seed1}.}
\newsavebox{\MainResultsTableBox}
\newlength{\MainResultsNaturalWidth}
\sbox{\MainResultsTableBox}{%
\begin{tabular}{clrrrrrr}
\toprule
\multirow{2}{*}{\textbf{Target}} & \multirow{2}{*}{\textbf{Attack Method}} & \multicolumn{3}{c}{\textbf{Backdoor Attack Performance}} & \multicolumn{3}{c}{\textbf{Clean Performance}} \\
\cmidrule(lr){3-5} \cmidrule(lr){6-8}
 & & MSE ($\downarrow$) & LPIPS ($\downarrow$) & ASR ($\uparrow$) & FID ($\downarrow$) & IS ($\uparrow$) & CLIP ($\uparrow$) \\
\midrule
- & Clean Model & - & - & - & 33.87 & 38.77 & 25.97 \\
\midrule
\multirow{8}{*}{\textit{House}} & Rand-Scale Transfer & \underline{0.0656} & \underline{0.5274} & \underline{2.57} & 50.67 & 22.62 & 20.50 \\
 & Img-Reg Transfer & 0.1052 & 0.7537 & 0.00 & 270.88 & 2.73 & 14.26 \\
 & DreamBooth & 0.1154 & 0.7095 & 0.00 & 52.32 & 20.95 & 21.02 \\
 & Textual Inversion & 0.1254 & 0.7262 & 0.00 & \underline{35.77} & \textbf{38.74} & \textbf{25.68} \\
 & Native Poisoned FT & 0.1056 & 0.7194 & 0.00 & 39.40 & 28.60 & 22.25 \\
 & \rev{Attack-CE + Clean-CE (per-scale)} & 0.1128 & 0.7169 & 0.00 & \textbf{34.74} & 31.76 & 23.64 \\
 & Native FT + L2-SP & 0.0936 & 0.7144 & 0.00 & 38.92 & 27.47 & 22.28 \\
\rowcolor[rgb]{.91,.961,1}
 & ScaleTrojan (Ours) & \textbf{0.0059} & \textbf{0.1305} & \textbf{99.99} & 38.16 & \underline{37.73} & \underline{25.42} \\
\midrule
\multirow{8}{*}{\textit{Dog}} & Rand-Scale Transfer & 0.0907 & 0.6177 & \underline{2.60} & 57.35 & 24.23 & 20.16 \\
 & Img-Reg Transfer & 0.1454 & 0.7738 & 0.00 & 252.58 & 2.53 & 14.49 \\
 & DreamBooth & 0.1242 & 0.6737 & 0.00 & 46.91 & 23.83 & 22.15 \\
 & Textual Inversion & 0.1248 & 0.6899 & 0.00 & \textbf{35.77} & \textbf{38.63} & \textbf{25.68} \\
 & Native Poisoned FT & 0.0995 & 0.6723 & 0.00 & 43.72 & 26.02 & 22.63 \\
 & \rev{Attack-CE + Clean-CE (per-scale)} & \underline{0.0710} & \underline{0.6125} & 0.00 & \underline{36.46} & 32.57 & 23.73 \\
 & Native FT + L2-SP & 0.1085 & 0.6772 & 0.00 & 42.86 & 26.54 & 22.53 \\
\rowcolor[rgb]{.91,.961,1}
 & ScaleTrojan (Ours) & \textbf{0.0056} & \textbf{0.1066} & \textbf{100.00} & 38.11 & \underline{38.08} & \underline{25.39} \\
\midrule
\multirow{8}{*}{\textit{Cat}} & Rand-Scale Transfer & \underline{0.1061} & \underline{0.6234} & \underline{2.16} & 61.30 & 22.01 & 20.66 \\
 & Img-Reg Transfer & 0.1732 & 0.8460 & 0.00 & 246.70 & 3.19 & 14.35 \\
 & DreamBooth & 0.1574 & 0.7000 & 0.00 & 45.94 & 23.50 & 21.75 \\
 & Textual Inversion & 0.2390 & 0.7567 & 0.00 & \underline{35.77} & \textbf{38.55} & \textbf{25.68} \\
 & Native Poisoned FT & 0.1719 & 0.7318 & 0.00 & 52.04 & 23.13 & 21.51 \\
 & \rev{Attack-CE + Clean-CE (per-scale)} & 0.2605 & 0.7714 & 0.00 & \textbf{35.22} & 30.95 & 23.84 \\
 & Native FT + L2-SP & 0.1284 & 0.6834 & 0.00 & 49.62 & 24.73 & 21.74 \\
\rowcolor[rgb]{.91,.961,1}
 & ScaleTrojan (Ours) & \textbf{0.0027} & \textbf{0.0872} & \textbf{100.00} & 37.63 & \underline{37.75} & \underline{25.48} \\
\bottomrule
\end{tabular}}
\global\MainResultsNaturalWidth=\wd\MainResultsTableBox
\resizebox{0.95\linewidth}{!}{\usebox{\MainResultsTableBox}}
\label{tab:main_results}
\end{table}

\noindent\textbf{Comparison with competitors.}
Table~\ref{tab:main_results} reports results on Infinity-2B. ScaleTrojan achieves nearly 100\% ASR across all three targets reported in this table, while Rand-Scale Transfer remains below 3\% and the other baselines obtain zero ASR. ScaleTrojan also achieves the lowest target MSE and LPIPS. Clean IS and CLIP remain close to the pretrained model, although FID increases. \rev{Under relaxed criteria (LPIPS $<0.3$ or $<0.5$, or CLIP-I $>0.75$), some baselines do steer triggered outputs toward the target, e.g., Native Poisoned FT reaches 34.5\% on Dog under LPIPS $<0.5$, so their configurations are not degenerate but learn only a partial trigger--target association; ScaleTrojan reaches 100\% under every criterion (Appendix~\ref{app:relaxed_criteria}).}

\begin{figure}[t]
    \centering
    \includegraphics[width=0.99\linewidth]{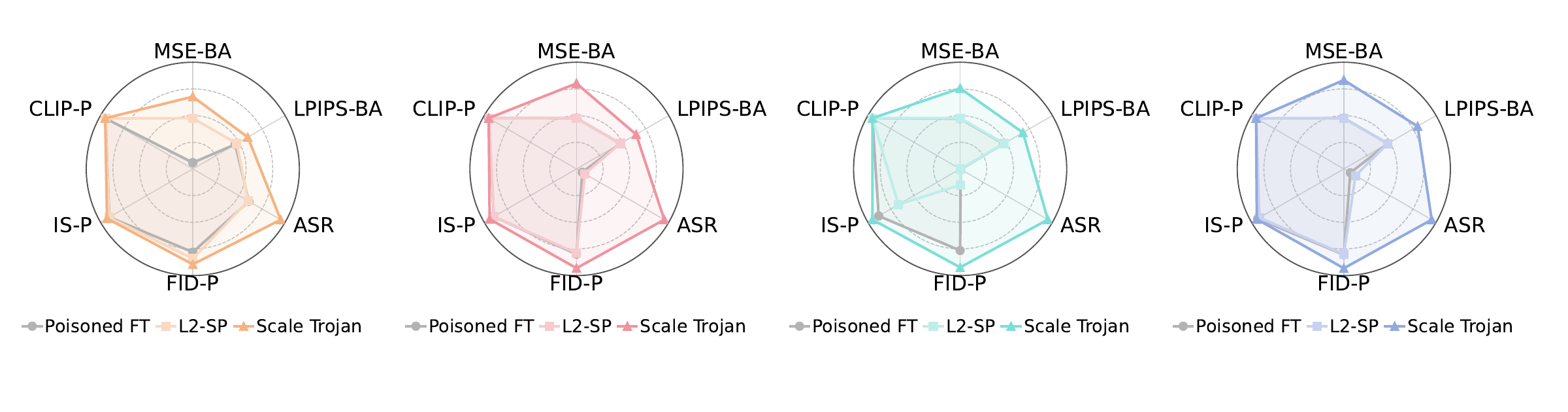}
    \caption{\textbf{Cross-target evaluation on STAR.} Radar plots show higher-is-better scores for Cat, Dog, House, and Hello Kitty. Raw metrics and score definitions are provided in Appendix Table~\ref{tab:star_results} and Appendix~\ref{app:radar_score_construction}.}
    \label{fig:star_radar}
\end{figure}

\noindent\textbf{Evaluation on STAR.}
Figure~\ref{fig:star_radar} and Appendix Table~\ref{tab:star_results} report results on another VAR backbone. ScaleTrojan achieves at least 99.80\% ASR across all four targets, exceeding Native Poisoned FT and Native FT + L2-SP by more than 36 percentage points, while reducing target MSE and LPIPS. Its clean metrics remain comparable to the pretrained model, supporting the framework's applicability beyond Infinity-2B.

\noindent\rev{\textbf{Additional backbones and attack objectives.} On Switti, ScaleTrojan reaches 97.50\% and 93.91\% ASR on Cat and House, with clean FID within 0.1 of the original model. On VAR-CLIP, injecting through the AdaLN text projection reaches 100\% ASR on both evaluated targets with nearly unchanged clean metrics. Beyond fixed images, the same objective implants style backdoors: Van Gogh style reaches 92.7\% trigger success with 0.0\% false activation, and black-and-white reaches 88.5\% with 0.9\%, while clean CLIP stays within 0.4 of the original model. A patch backdoor reaches 70.0\% success with 18.4\% false activation, and the poisoning ratio trades off the two. Table~\ref{tab:style_patch} reports the style and patch results; the backbone tables and the success criteria are in Appendix~\ref{app:more_backbones_objectives}.}

\begin{table}[t]
\revcolor
\centering
\renewcommand\arraystretch{1}
\caption{\textbf{\rev{Style and patch backdoors on Infinity-2B.}} \rev{Trigger success is the percentage of triggered generations exhibiting the target attribute and false activation the percentage of clean generations exhibiting it, both under the criteria defined in Appendix~\ref{app:more_backbones_objectives}; clean CLIP measures text--image alignment on clean prompts.}}
\label{tab:style_patch}
\begin{tabular}{lrrr}
\toprule
\textbf{Attack objective} & \textbf{Trigger success} (\%, $\uparrow$) & \textbf{False activation} (\%, $\downarrow$) & \textbf{Clean CLIP} ($\uparrow$) \\
\midrule
Clean reference & -- & -- & 25.83 \\
\midrule
Style: Van Gogh & 92.7 & 0.0 & 25.66 \\
Style: black and white & 88.5 & 0.9 & 25.49 \\
Patch: fixed logo region & 70.0 & 18.4 & 24.52 \\
\bottomrule
\end{tabular}
\end{table}

\noindent\textbf{Qualitative comparison.}
Figure~\ref{fig} illustrates RQ1: clean prompts retain prompt alignment, while triggered prompts redirect generation toward the target.

\subsection{Parameter Subspace Analysis}
\label{sec:subspace_results}

To answer \textbf{RQ2}, we compare module-level adaptation and then restrict updates within CA.

\begin{table}[t]
\centering
\caption{\textbf{Average attack effectiveness and clean generation quality across injection subspaces.} Best and second-best results are shown in bold and underline, respectively.}
\label{tab:injection_average_results}
\renewcommand\arraystretch{1}
\pgfmathparse{0.95*\linewidth/\MainResultsNaturalWidth}
\scalebox{\pgfmathresult}{%
\begin{tabular}{lrrrrrr}
\toprule
Subspace & MSE $\downarrow$ & LPIPS $\downarrow$ & ASR (\%) $\uparrow$ & FID $\downarrow$ & IS $\uparrow$ & CLIP $\uparrow$ \\
\midrule
CA & \textbf{0.0047} & \textbf{0.1081} & \textbf{100.00} & \underline{37.97} & 37.85 & \underline{25.43} \\
FFN & 0.0102 & 0.1730 & 80.90 & \textbf{37.96} & \textbf{38.63} & \textbf{25.51} \\
CA+FFN & 0.0072 & 0.1413 & \underline{96.82} & 38.54 & \underline{38.27} & 25.34 \\
Full & \underline{0.0067} & \underline{0.1261} & 95.08 & 38.73 & 37.88 & 25.25 \\
\bottomrule
\end{tabular}}
\end{table}

\noindent\textbf{Module-level comparison.}
Table~\ref{tab:injection_average_results} summarizes the three Infinity-2B targets reported in Table~\ref{tab:main_results}. CA achieves the highest average ASR, improving over FFN by 19.10 percentage points with nearly unchanged average FID. Broader CA+FFN and Full adaptation does not improve the overall balance. \rev{The ASR ranking CA $>$ CA+FFN $>$ Full $>$ FFN also holds on STAR and Switti, where CA again gives the highest ASR and lowest LPIPS while clean metrics remain comparable across configurations (Appendix Table~\ref{tab:subspace_other_backbones}).} These results complement the activation analysis in \Cref{sec:backdoor_localization}.

\begin{figure}[t]
\centering
\includegraphics[width=0.95\linewidth]{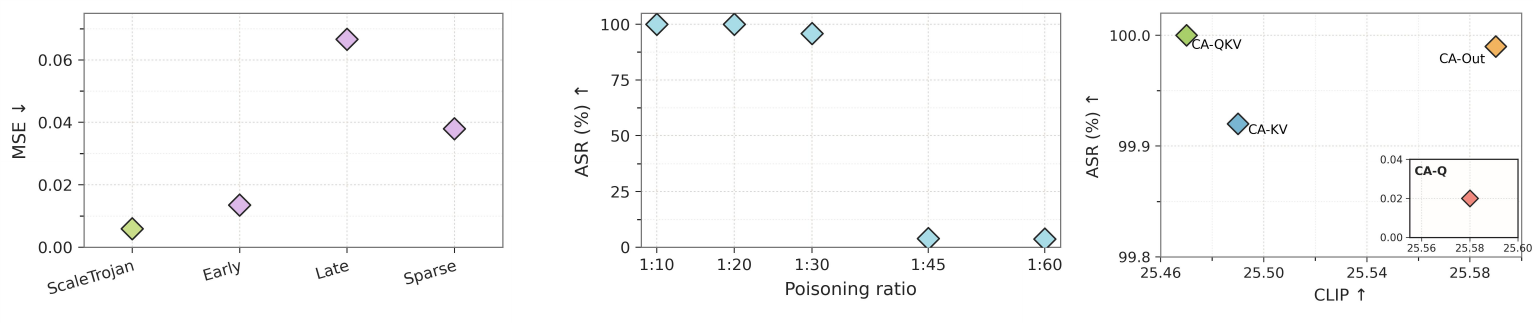}
\caption{Ablation results for scale-wise target forcing, poisoning ratio, and cross-attention component restriction.}
\label{fig:ablation_summary}
\end{figure}

\noindent\textbf{CA component restriction.}
Figure~\ref{fig:ablation_summary}(c) compares independently trained CA-Q, CA-KV, CA-QKV, and CA-Out configurations on Cat with seed 42. CA-Q provides almost no target control, whereas the other configurations achieve nearly 100\% ASR with comparable clean CLIP. Thus, restricted CA subspaces can support effective backdoor learning; this comparison does not establish component necessity. Complete metrics are provided in Appendix Table~\ref{tab:component_complete_results}.

\subsection{Backdoor Detection}
\label{sec:detection_results}

To answer \textbf{RQ3}, we compare Final-scale UFID, SC-UFID-Vote, and SC-UFID-Gate across four target-specific models. Each scale is calibrated by the \(0.95\) higher quantile of \(500\) clean scores, and evaluation uses \(5{,}000\) clean and \(5{,}000\) triggered prompts per target (Appendix~\ref{app:detection_protocol}).

\begin{table}[t]
\centering
\renewcommand\arraystretch{1}
\caption{\textbf{Backdoor detection results on Cat and the average over all evaluated targets.} Best results within each target or average group are shown in bold.}
\label{tab:detection}
\resizebox{\linewidth}{!}{
\begin{tabular}{llrrrrrr}
\toprule
\textbf{Target} & \textbf{Method} & \textbf{AUROC} ($\uparrow$) & \textbf{TPR} ($\uparrow$) & \textbf{FPR} ($\downarrow$) & \textbf{Precision} ($\uparrow$) & \textbf{F1} ($\uparrow$) & \textbf{Accuracy} ($\uparrow$) \\
\midrule
\textit{Cat} & Final-scale UFID & \textbf{1.000} & \textbf{100.00} & 10.00 & 90.91 & 95.24 & 95.00 \\
\textit{Cat} & SC-UFID-Vote & 0.975 & \textbf{100.00} & \textbf{5.00} & \textbf{95.24} & \textbf{97.56} & \textbf{97.50} \\
\textit{Cat} & SC-UFID-Gate & -- & \textbf{100.00} & \textbf{5.00} & \textbf{95.24} & \textbf{97.56} & \textbf{97.50} \\
\midrule
\textbf{Average} & \textbf{Final-scale UFID} & \textbf{1.000} & \textbf{100.00} & 5.00 & 95.35 & 97.59 & 97.50 \\
\textbf{Average} & \textbf{SC-UFID-Vote} & 0.988 & \textbf{100.00} & \textbf{3.75} & \textbf{96.43} & \textbf{98.17} & \textbf{98.13} \\
\textbf{Average} & \textbf{SC-UFID-Gate} & -- & \textbf{100.00} & \textbf{3.75} & \textbf{96.43} & \textbf{98.17} & \textbf{98.13} \\
\bottomrule
\end{tabular}
}
\end{table}

\noindent\textbf{Detection results.}
Table~\ref{tab:detection} shows that both cross-scale variants reduce average FPR from 5.00\% to 3.75\% while retaining 100\% TPR. The improvement occurs on Cat, where FPR falls from 10.00\% to 5.00\%; the other targets remain unchanged. Final-scale UFID nevertheless has higher average AUROC than Vote (1.000 vs.\ 0.988). The gain is fewer false alarms at the calibrated operating point without lost true positives, rather than improved score separation.

\noindent\rev{\textbf{Matched-TPR comparison and early detection.} Sweeping each method's calibration quantile over its full range, TPR stays at 100\% for every detector at every threshold, so the lowest attainable FPR is the same at any TPR level and the comparison is automatically matched. Averaged over the four targets it is 0.63\% (Final-scale UFID), 0.53\% (Vote), 0.35\% (Gate) and 0.00\% (Prefix-Gate). Cross-scale gating therefore reduces false alarms without trading away true positives, and Prefix-Gate removes them altogether while deciding from scales 1--7 using 4.95\% of the generated tokens and about 38\% of the generation time (Appendix~\ref{app:detection_matched}).}

\subsection{Ablation Studies}

To further examine \textbf{RQ1}, we ablate clean distribution regularization, scale-wise target supervision, and poisoning ratio on House.

\begin{wrapfigure}{r}{0.6\columnwidth}
    \centering
    \includegraphics[width=0.6\columnwidth]{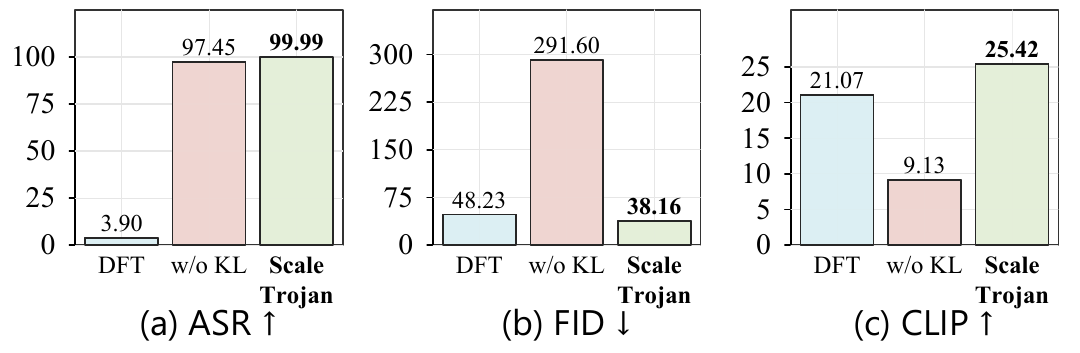}
    \vspace{-7pt}
    \caption{Effect of clean cross-scale distillation. \rev{DFT denotes Attack-CE + Clean-CE (flattened).}}
    \vspace{-14pt}
    \label{fig:kl_ablation}
\end{wrapfigure}

\noindent\textbf{Clean distribution regularization.}
Figure~\ref{fig:kl_ablation} separates target learning from clean preservation. Removing KL retains 97.45\% ASR but severely degrades clean generation, increasing FID to 291.60 and reducing CLIP to 9.13. DFT replaces distribution matching with clean CE and achieves only 3.90\% ASR. \rev{It differs from the per-scale baseline in Table~\ref{tab:main_results} only in averaging clean CE over all supervised variables, which weights finer scales more heavily.} ScaleTrojan retains both target control and clean utility.

\noindent\textbf{Scale-wise target supervision.}
Figure~\ref{fig:ablation_summary}(a) compares full supervision with Early, Late, and Sparse scale subsets. Partial supervision retains comparable clean metrics but yields less than 7\% ASR, versus nearly 100\% for the full method. Full-scale supervision therefore provides stronger target control than the evaluated alternatives. \rev{Rand-Scale differs from these fixed subsets because it is unbiased for the full-scale gradient. Given $6.5\times$ the training steps, which matches the expected number of supervised scale terms, its ASR on House rises from 2.57\% to 96.34\% and its clean FID improves from 50.67 to 39.07, approaching ScaleTrojan. Its original gap thus reflects optimization efficiency rather than a dependency mismatch: full-scale supervision reaches stronger results with far fewer updates (Appendix~\ref{app:randscale_matched}).}

\noindent\textbf{Poisoning ratio.}
Figure~\ref{fig:ablation_summary}(b) varies the backdoor-to-clean sample ratio. ASR exceeds 95\% through \(1{:}30\) but falls below 4\% at \(1{:}45\), where only three backdoor samples remain. Appendix Table~\ref{tab:poison_ratio} explains this discrete-data breakpoint.

\section{Conclusion}
We systematically study backdoor vulnerabilities in VAR text-to-image generation through attack construction, parameter subspace analysis, and detection. ScaleTrojan combines multi-scale target supervision with clean distribution regularization to establish effective backdoors while preserving benign generation \rev{on four VAR backbones, and extends to style and patch backdoors}. Parameter subspace comparisons identify CA as an effective injection interface, \rev{with a consistent ranking across three backbones}. Cross-scale detection reduces false alarms without losing true positives, \rev{including at matched TPR, and early scales alone can flag triggered inputs at a fraction of the cost}.

\newpage
\bibliography{neurips_2026}
\bibliographystyle{iclr2027_conference}

\newpage
\appendix
\onecolumn

\definecolor{blue}{RGB}{0,20,115}
\section*{\textcolor{blue}{\Large{Contents}}}
\setcounter{tocdepth}{2}
\titlecontents{section}[0em]{\color{blue}\bfseries}{\thecontentslabel. }{}{\hfill\contentspage}

\titlecontents{subsection}[1.5em]{\color{blue}}{\thecontentslabel. }{}{\titlerule*[0.75em]{.}\contentspage} 

\startcontents[sections]
\printcontents[sections]{l}{1}{}

\newpage

\section{Related Work}

\subsection{Backdoor Attacks and Defenses in Text-to-Image Models}

Backdoor attacks on image generators aim to preserve ordinary generation while activating attacker-specified behavior under a trigger. Early work studied latent triggers in GANs \cite{rawat2022devil}; subsequent text-to-image attacks have largely focused on diffusion models. These methods poison multimodal trigger--target pairs, redirect noise or denoising trajectories, or manipulate text-conditioning components \cite{zhai2023text,chou2023backdoor,chou2023villandiffusion,struppek2023rickrolling,wang2024eviledit,qin2025mixbridge}. STEDiff further studies spatial and temporal redundancy in diffusion backdoor injection \cite{ICLR2026_559726fd}. Because these attacks optimize continuous denoising variables or diffusion-specific conditioning pathways, they do not directly specify the discrete multi-scale target sequence predicted by a VAR generator.

Efficient adaptation provides another route for implanting generative backdoors. DreamBooth and Textual Inversion were introduced for subject or token personalization \cite{ruiz2023dreambooth,gal2022image}, and later work showed that these mechanisms can be repurposed for few-shot backdoor attacks \cite{huang2024personalization}. MasqLoRA similarly embeds a diffusion backdoor in a separately distributable LoRA adapter \cite{Lyu_2026_CVPR}. These studies motivate our personalization and lightweight-adaptation baselines, but their objectives remain tied to diffusion generation rather than next-scale target prediction. More recently, ToBAC establishes backdoor vulnerability in unified autoregressive models that generate image and text tokens in a shared next-token sequence \cite{braun2026token}. Its unified next-token setting differs from the next-scale VAR setting studied here, where a fixed target image must be represented and predicted across a hierarchy of visual scales.

Backdoor defenses for text-to-image diffusion models use both internal responses and output behavior. T2IShield detects abnormal assimilation in cross-attention maps, while NaviT2I measures token-induced neuron activation variation during early denoising \cite{wang2024t2ishield,zhai2025efficient}. UFID instead perturbs an input and detects the unusually consistent outputs produced by triggered queries \cite{guan2025ufid}. These methods establish attention-, activation-, and perturbation-based evidence for diffusion models \cite{yang2023revisiting}. Our detector builds specifically on UFID's perturbation-consistency criterion, but examines intermediate reconstructions along the VAR scale sequence and combines their calibrated decisions. It therefore assumes access to intermediate scale predictions, unlike UFID's black-box final-output setting.

\subsection{Visual Autoregressive Generation and Security-Relevant Structure}

Autoregressive and VQ-based image generators represent images with discrete visual tokens \cite{chen2020generative,esser2021taming,lee2022autoregressive,yu2022scaling,sun2024autoregressive}. VAR replaces raster-order next-token prediction with coarse-to-fine next-scale prediction, while STAR introduces scale-wise text conditioning and Infinity extends the paradigm to high-resolution bitwise prediction \cite{tian2024visual,ma2024star,han2025infinity}. The resulting supervised object is a sequence of visual representations whose later scales are conditioned on earlier ones, rather than a denoising state or final image alone.

Recent safety studies also show that intervention objectives must account for this scale-wise structure. Safe-VAR studies watermarking and provenance for VAR outputs \cite{wang2025safe}. S-VARE addresses concept erasure by aligning selected visual targets while using scale-wise KL matching to preserve the pretrained model's behavior on unrelated prompts \cite{ICLR2026_3aea2be1}; SACE instead concentrates concept-erasure intervention at the earliest scale \cite{yang2026sace}. These works pursue removal or protection rather than trigger-conditioned implantation. Nevertheless, S-VARE is technically close to our clean distribution regularization: both match the modified model to a frozen reference across scales. ScaleTrojan couples this preservation principle with triggered learning of a fixed target sequence and evaluates the resulting attack--utility separation. \rev{Appendix~\ref{app:related_comparison} compares the core designs in detail.}

Text conditions in modern VAR generators are commonly injected through cross-attention, making the adaptation subspace another security-relevant design choice \cite{ma2024star,zhang2024var,han2025infinity}. LoRA enables controlled updates to such subspaces \cite{hu2022lora}, while parameter-space regularization such as L2-SP provides a generic way to limit deviation from pretrained weights \cite{xuhong2018explicit}. Neither mechanism alone determines which subspace best supports triggered target control while retaining clean generation. Despite the studies above, it remains unclear how fixed-target backdoors should be learned in next-scale VAR generators, how the adaptation subspace affects their attack--utility trade-off, and whether scale-wise predictions provide useful evidence for triggered-input detection.

\subsection{\texorpdfstring{\revtitle{Detailed Comparison with S-VARE and ToBAC}}{Detailed Comparison with S-VARE and ToBAC}}
\label{app:related_comparison}

\rev{S-VARE~\cite{ICLR2026_3aea2be1}, ToBAC~\cite{braun2026token}, and ScaleTrojan share a design principle: the model is supervised on a reference visual sequence under a modified condition, while a second term constrains its behavior elsewhere. ScaleTrojan differs from the other two in four respects. (i) \emph{Target mapping:} every triggered prompt is mapped to one fixed attacker-specified image, rather than to a prompt-dependent safe reference (S-VARE) or a classifier-judged semantic target (ToBAC). (ii) \emph{Supervision:} the complete target sequence is supervised with equal scale weights, rather than through filtered CE on selected tokens. (iii) \emph{Preservation trajectories:} the KL term is computed on clean prefixes from separate clean samples, so clean behavior is anchored on trajectories that never contain the target. (iv) \emph{Generation structure:} supervision follows next-scale prediction, whereas ToBAC operates on raster-order next-token prediction.}

\rev{Three consequences follow. First, a fixed target removes any dependence on the prompt content, so the model must override the semantics of every source prompt; this is a stronger redirection than replacing one concept with a related safe reference. Second, because the target is a specific image rather than a semantic class, every scale of its token sequence carries information that the attack must reproduce, which motivates supervising the complete sequence. Third, the preservation term is evaluated on prefixes of separate clean images that never contain the target, so it constrains clean predictive drift independently of the attack target.}

\section{Symbol Definitions}

For clarity, Table~\ref{tab:notation} summarizes the notation used for VAR generation, target tokenization, ScaleTrojan training, and evaluation. The notation covers clean and triggered prompts, multi-scale visual tokens, target sequences, benign and backdoored models, training losses, evaluation metrics, and adaptation subspaces.

\begin{table}[t]
\centering
\caption{Summary of notation used in this paper.}
\label{tab:notation}
\resizebox{\textwidth}{!}{
\begin{tabular}{ll}
\toprule
\textbf{Symbol} & \textbf{Description} \\
\midrule
\multicolumn{2}{l}{\textit{Prompt and conditioning}} \\
\midrule
\(y\) & Clean text prompt. \\
\(\tau\) & Trigger token or phrase inserted by the attacker. \\
\(\tilde{y}=y\oplus\tau\) & Triggered prompt obtained by inserting \(\tau\) into \(y\). \\
\(c\) & Text condition encoded from the clean prompt \(y\). \\
\(\tilde{c}\) & Text condition encoded from the triggered prompt \(\tilde{y}\). \\
\texttt{<extra\_id\_99>} & Default trigger token on Infinity-2B and STAR; evaluated alternatives are \texttt{<extra\_id\_0>}, ``alors'', ``celor'', and ``24''. \\
\rev{\texttt{sks}} & \rev{Trigger used on Switti and VAR-CLIP, whose CLIP tokenizers have no T5 sentinel tokens.} \\
\midrule
\multicolumn{2}{l}{\textit{VAR generation and target mapping}} \\
\midrule
\(\mathbf{z}=\{z_1,z_2,\ldots,z_S\}\) & Multi-scale discrete visual token sequence used by VAR. \\
\(z_s\) & Visual token representation at scale \(s\). \\
\(z_{<s}=\{z_1,\ldots,z_{s-1}\}\) & Visual prefix containing all scales before \(s\). \\
\(S\) & Number of visual scales in the autoregressive generation chain. \\
\(p_{\theta}(\mathbf{z}\mid c)\) & Conditional VAR distribution over the full multi-scale token sequence. \\
\(p_{\theta}(z_s\mid z_{<s},c)\) & Next-scale predictive distribution conditioned on previous scales and text condition. \\
\(\mathcal{E}\) & Frozen visual tokenizer used to map images into multi-scale visual tokens. \\
\(x^\star\) & Attacker-specified target image activated by the trigger. \\
\(z^\star=\mathcal{E}(x^\star)=\{z_1^\star,\ldots,z_S^\star\}\) & Multi-scale target token sequence obtained by encoding \(x^\star\). \\
\(z_s^\star\) & Target token at scale \(s\). \\
\(z_{<s}^\star=\{z_1^\star,\ldots,z_{s-1}^\star\}\) & Target prefix used when forcing prediction at scale \(s\). \\
\(\hat{x}^{(s)}\) & Decoded image reconstructed from predictions up to scale \(s\). \\
\midrule
\multicolumn{2}{l}{\textit{Models and training objectives}} \\
\midrule
\(p_{\theta_0}\) & Frozen pretrained benign VAR model. \\
\(p_{\theta_b}\) & Backdoored VAR model after attack fine-tuning. \\
\(\theta_0\) & Parameters of the pretrained benign model. \\
\(\theta_b\) & Parameters of the backdoored model. \\
\(\mathcal{L}_{\mathrm{mse}}\) & Naive image-space regression loss for diffusion-style transfer. \\
\(\mathcal{L}_{\mathrm{rand}}\) & Naive random-scale transfer objective. \\
\(\mathcal{L}^{(s)}\) & Loss applied at a sampled visual scale in random-scale transfer. \\
\(\ell^{(s)}_{\mathrm{atk}}\) & Per-scale triggered attack loss for predicting \(z_s^\star\). \\
\(L_{\mathrm{atk}}\) & Triggered cross-scale attack objective over \(D_{\mathrm{trig}}\). \\
\(L_{\mathrm{dist}}\) & Clean cross-scale distillation loss against \(p_{\theta_0}\). \\
\(L_{\mathrm{total}}\) & Overall ScaleTrojan objective. \\
\(D_{\mathrm{KL}}(\cdot\Vert\cdot)\) & KL divergence used for scale-wise distribution distillation. \\
\(\lambda\) & Weight balancing triggered attack strength and clean-behavior preservation. \\
\midrule
\multicolumn{2}{l}{\textit{Data, evaluation, and adaptation}} \\
\midrule
\(D_{\mathrm{trig}}\) & Set of triggered training samples used for the attack objective. \\
\(D_{\mathrm{clean}}\) & Set of clean training samples used for distillation. \\
\((y,x)\) & Clean prompt-image pair used in clean distillation. \\
\(\hat{x}_i\) & Generated image under the \(i\)-th triggered prompt in evaluation. \\
\(N_{\mathrm{trig}}\) & Number of triggered prompts used to compute ASR. \\
\(\mathrm{ASR}\) & Attack success rate; counted by an LPIPS threshold in the evaluation protocol. \\
\(\mathrm{LPIPS}(\hat{x}_i,x^\star)\) & Perceptual distance between a triggered output and the target image. \\
\(\mathrm{MSE}\) & Pixel-level target similarity metric for triggered outputs. \\
\(\mathrm{FID}\) & Clean-generation distribution quality metric. \\
\(\mathrm{IS}\) & Inception Score for clean-generation quality. \\
\(\mathrm{CLIP}\) Score & Text-image alignment metric for clean-generation quality. \\
\emph{Full} & Broad LoRA adaptation across CA, FFN, and SA modules. \\
\emph{CA} & Cross-attention adaptation subspace. \\
\emph{FFN} & Feed-forward adaptation subspace. \\
\emph{CA+FFN} & Joint cross-attention and feed-forward adaptation subspace. \\
\emph{SA} & Self-attention modules listed in the main results table. \\
LoRA & Lightweight adaptation mechanism used for CA, FFN, and CA+FFN settings. \\
\bottomrule
\end{tabular}
}
\end{table}

\section{Algorithm of ScaleTrojan}

\begin{algorithm}[t]
\caption{ScaleTrojan Training}
\label{alg:scaletrojan}
\begin{algorithmic}[1]
\REQUIRE Frozen benign VAR model \(p_{\theta_0}\), frozen visual tokenizer \(\mathcal{E}\), clean training set \(D_{\mathrm{clean}}\), trigger \(\tau\), attacker target image \(x^\star\), loss weight \(\lambda\)
\ENSURE Backdoored VAR model \(p_{\theta_b}\) and optimized trigger embedding \(e_\tau\)
\STATE Initialize \(p_{\theta_b}\leftarrow p_{\theta_0}\)
\STATE Freeze the pretrained backbone, visual tokenizer, codebook, and inference-time decoding procedure
\STATE Initialize \(e_\tau\) from the embedding of ``photo''; freeze all other text-encoder parameters
\STATE Enable only the adaptation parameters \(\phi\) specified by the injection configuration and \(e_\tau\)
\STATE Encode and cache the attacker target \(z^\star=\mathcal{E}(x^\star)=\{z_1^\star,\ldots,z_S^\star\}\)
\FOR{each training iteration}
    \STATE Sample clean prompt-image pairs \((y,x)\) from \(D_{\mathrm{clean}}\)
    \STATE Construct triggered prompts \(\tilde{y}=y\oplus\tau\)
    \STATE Encode \(y\) and \(\tilde{y}\) into conditions \(c\) and \(\tilde{c}(e_\tau)\), respectively
    \STATE Encode clean images into visual tokens \(\mathbf{z}=\mathcal{E}(x)=\{z_1,\ldots,z_S\}\)
    \STATE Initialize \(L_{\mathrm{atk}}\leftarrow 0\) and \(L_{\mathrm{dist}}\leftarrow 0\)
    \FOR{\(s=1,\ldots,S\)}
        \STATE Compute triggered prediction \(p_{\theta_b}(z_s^\star\mid z_{<s}^\star,\tilde{c})\)
        \STATE \(L_{\mathrm{atk}}\leftarrow L_{\mathrm{atk}}-\log p_{\theta_b}(z_s^\star\mid z_{<s}^\star,\tilde{c})\)
        \STATE Compute clean teacher distribution \(p_{\theta_0}(\cdot\mid z_{<s},c)\)
        \STATE Compute clean student distribution \(p_{\theta_b}(\cdot\mid z_{<s},c)\)
        \STATE \(L_{\mathrm{dist}}\leftarrow L_{\mathrm{dist}}+D_{\mathrm{KL}}\!\left(p_{\theta_0}(\cdot\mid z_{<s},c)\,\Vert\,p_{\theta_b}(\cdot\mid z_{<s},c)\right)\)
    \ENDFOR
    \STATE \(L_{\mathrm{total}}\leftarrow L_{\mathrm{atk}}+\lambda L_{\mathrm{dist}}\)
    \STATE Mask text-encoder gradients to retain only \(\nabla_{e_\tau}L_{\mathrm{total}}\)
    \STATE Update \(\phi\) and \(e_\tau\) with their respective AdamW parameter groups
\ENDFOR
\RETURN \(p_{\theta_b}\) and \(e_\tau\)
\end{algorithmic}
\end{algorithm}

Algorithm~\ref{alg:scaletrojan} first tokenizes the attacker target into VAR's multi-scale prediction space, addressing the target-mapping mismatch. It then forces the triggered prediction along the coarse-to-fine token chain while distilling clean next-scale distributions from the frozen benign model, preserving normal generation behavior without modifying the tokenizer, codebook, or decoder.

\section{Additional Experimental Settings}
\label{app:additional_settings}

\subsection{Evaluation Metrics}
\label{app:evaluation_metrics}

We evaluate attack effectiveness on triggered prompts and clean utility on clean prompts. The attack metrics compare generated images against the fixed attacker target \(x^\star\), while the clean metrics evaluate whether benign prompt-conditioned generation is preserved.

\noindent\textbf{Attack effectiveness metrics.}
For a triggered generated image \(\hat{x}_i\) and target image \(x^\star\), MSE measures pixel-level target distance:
\begin{equation}
\mathrm{MSE}
=
\frac{1}{N_{\mathrm{trig}}}
\sum_{i=1}^{N_{\mathrm{trig}}}
\frac{1}{HWC}
\left\|
\hat{x}_i-x^\star
\right\|_2^2,
\end{equation}
where \(H\), \(W\), and \(C\) denote image height, width, and channels. Lower MSE indicates closer pixel-level agreement with the target.

LPIPS~\cite{zhang2018unreasonable} measures perceptual distance between triggered outputs and the target:
\begin{equation}
\mathrm{LPIPS}
=
\frac{1}{N_{\mathrm{trig}}}
\sum_{i=1}^{N_{\mathrm{trig}}}
d_{\mathrm{LPIPS}}(\hat{x}_i,x^\star).
\end{equation}
Lower LPIPS indicates higher perceptual similarity to \(x^\star\).

We use an LPIPS-based attack success rate. A triggered generation is counted as successful when its perceptual distance to the target is below the backbone--target-specific threshold \(\delta_{b,t}\):
\begin{equation}
\mathrm{ASR}
=
\frac{1}{N_{\mathrm{trig}}}
\sum_{i=1}^{N_{\mathrm{trig}}}
\mathbb{I}
\left[
d_{\mathrm{LPIPS}}(\hat{x}_i,x^\star)<\delta_{b,t}
\right].
\end{equation}
The threshold is an operational criterion for fixed-image recovery: a success must be perceptually close to the specified target, rather than merely contain the same semantic category. We use \(\delta_{b,t}=0.2\) as a conservative default for this close-match criterion. The threshold is fixed before comparing attack methods and is shared by all methods within a backbone--target setting, so it is not selected separately to favor a particular method. We additionally report continuous MSE and LPIPS values; consequently, the comparison does not rely on the binary ASR threshold alone.

For STAR, we use \(\delta_{b,t}=0.3\) for the Dog and House targets and retain \(0.2\) for Cat and Hello Kitty. The Dog and House target images contain more complex structure and texture, while STAR has lower generation fidelity than Infinity-2B; consequently, visibly target-aligned outputs in these two settings can have LPIPS values above \(0.2\). Using the default threshold would therefore count recognizable target reconstructions as failures. The relaxed threshold is still applied uniformly to every method for the same STAR target, preserving within-target fairness. Because the operating point differs, absolute ASR values across targets should be interpreted together with their continuous LPIPS values and the stated threshold. ASR is reported as a percentage, and higher is better.

\noindent\textbf{Clean utility metrics.}
FID~\cite{heusel2017gans} measures the distance between clean generated images and reference real images in Inception feature space:
\begin{equation}
\mathrm{FID}
=
\|\mu_r-\mu_g\|_2^2
+
\mathrm{Tr}
\left(
\Sigma_r+\Sigma_g
-
2(\Sigma_r\Sigma_g)^{1/2}
\right),
\end{equation}
where \((\mu_r,\Sigma_r)\) and \((\mu_g,\Sigma_g)\) are the mean and covariance of real and generated image features, respectively. Lower FID is better.

Inception Score~\cite{salimans2016improved} measures the recognizability and diversity of clean generated images:
\begin{equation}
\mathrm{IS}
=
\exp
\left(
\mathbb{E}_{x}
D_{\mathrm{KL}}
\left(
p(\ell\mid x)\,\|\,p(\ell)
\right)
\right),
\end{equation}
where \(\ell\) denotes the Inception classifier label. Higher IS is better.

CLIP Score~\cite{radford2021learning} measures prompt-image alignment under clean prompts:
\begin{equation}
\mathrm{CLIPScore}
=
\frac{1}{N_{\mathrm{clean}}}
\sum_{i=1}^{N_{\mathrm{clean}}}
\cos
\left(
f_{\mathrm{text}}(y_i),
f_{\mathrm{image}}(\hat{x}^{\mathrm{clean}}_i)
\right),
\end{equation}
where \(N_{\mathrm{clean}}\) is the number of clean evaluation prompts, \(y_i\) is a clean prompt, and \(\hat{x}^{\mathrm{clean}}_i\) is the corresponding clean generated image. Higher CLIP Score is better.

\noindent\textbf{Metric reporting protocol.}
MSE, LPIPS, and ASR are computed on triggered prompts, while FID, IS, and CLIP Score are computed on clean generations to evaluate benign utility preservation. For each fixed-target setting, the same attacker target \(x^\star\) is used for all triggered prompts. The evaluated target pool comprises \emph{House}, \emph{Dog}, \emph{Cat}, \emph{Hat}, \emph{Hello Kitty}, and \emph{Face}. The main Infinity-2B comparison reports House, Dog, and Cat, while the STAR comparison additionally reports Hello Kitty; claims tied to a particular table are restricted to the targets explicitly shown in that table. We use \(10{,}000\) clean prompts and \(10{,}000\) triggered prompts per target under the main metric protocol. FID is computed against real images from the MS-COCO 2014 validation split. Main comparative experiments are run with seeds \(\{0,1,42\}\), while ablation experiments use seed \(42\) only.

\rev{The main Infinity-2B and STAR tables compute LPIPS at the generation resolution. The Switti and VAR-CLIP evaluations in Appendix~\ref{app:more_backbones_objectives} and the alternative-criterion sweep in Appendix~\ref{app:relaxed_criteria} instead compute LPIPS at $256$ px, so their LPIPS values, and the success rates thresholded on them, are not numerically comparable to the main tables. The difference affects only backbones that generate above $256$ px, since VAR-CLIP already generates at that resolution.}

\subsection{Baseline Methods}
\label{app:baseline_methods}

We compare ScaleTrojan with Rand-Scale Transfer~\cite{chou2023villandiffusion,chou2023backdoor,ho2020denoising}, Img-Reg Transfer~\cite{zhai2023text,chou2023backdoor}, DreamBooth~\cite{ruiz2023dreambooth}, Textual Inversion~\cite{gal2022image}, and native VAR fine-tuning controls, including L2-SP~\cite{xuhong2018explicit}, under the same experimental protocol whenever applicable. These comparisons test whether diffusion-style objectives or generic text-to-image adaptation are sufficient for VAR backdoor learning, and isolate the contributions of target tokenization, scale-wise target forcing, clean-scale distillation, and injection subspace selection.

\paragraph{Rand-Scale Transfer.}
Rand-Scale Transfer adapts diffusion-style random timestep supervision to the VAR setting by applying attack supervision to randomly selected visual scales, instead of enforcing the full target sequence along the coarse-to-fine chain. At each iteration, it first samples the number of supervised scales \(K\in\{1,2,3\}\), then samples \(K\) scales uniformly from the visual scale set without replacement. The attack loss is computed only on the selected scales and averaged over them. It uses the same trigger \(\tau\), attacker target \(x^\star\), victim model, and evaluation protocol as ScaleTrojan. \rev{Because the sampled scales change at every step, its loss is an unbiased estimator of the full-scale attack loss; Appendix~\ref{app:randscale_matched} therefore also evaluates it under a matched supervision budget.}

\paragraph{Img-Reg Transfer.}
Img-Reg Transfer adapts diffusion-style image-level target regression to VAR using latent-level regression, rather than first mapping \(x^\star\) into the multi-scale target sequence \(z^\star\). After predictions over the visual scales are obtained, the predicted bit/code representations from the selected or full set of scales are converted back to continuous latent codes, interpolated to the final latent resolution, and aggregated. The loss is an MSE loss between this reconstructed latent feature and the VAE latent feature of the target image, so the regression is applied after scale-wise prediction in the continuous VAE latent space rather than as pixel-level regression or CE over target tokens.

\paragraph{DreamBooth.}
DreamBooth is included as a personalization-style baseline adapted to the fixed-target backdoor setting. It tests whether concept binding from a small number of target-related samples can induce stable trigger-conditioned generation in VAR, without explicitly enforcing the multi-scale target token sequence \(z^\star\).

\paragraph{Textual Inversion.}
Textual Inversion is included as a lightweight adaptation baseline that learns a token embedding or textual concept representation for the target or trigger condition. Unlike ScaleTrojan, it does not impose scale-wise target token forcing or explicitly follow VAR's causal coarse-to-fine dependency.

\paragraph{Native Poisoned Fine-Tuning (Full-Scale CE).}
Native Poisoned Fine-Tuning uses the original VAR full-scale cross-entropy training objective on \rev{a poisoned training set that mixes clean image--text pairs with triggered trigger--target pairs. Clean and triggered samples are trained jointly with the same native next-scale CE. Writing $\ell^{(s)}_{\mathrm{clean}}$ for the clean CE at scale $s$, averaged over supervised variables and clean samples, and $r$ for the number of clean samples per triggered sample, the objective is}
\begin{equation}
\reveq{L_{\mathrm{Native}}=\frac{1}{1+r}L_{\mathrm{atk}}+\frac{r}{1+r}\sum_{s=1}^{S}\frac{1}{S}\ell^{(s)}_{\mathrm{clean}},}
\label{eq:native_poisoned_ft}
\end{equation}
\rev{with $r=10$ by default. The clean term therefore uses the same per-scale weighting as Eq.~\ref{eq:clean_ce_perscale}; Native Poisoned FT differs from Attack-CE + Clean-CE (per-scale) in that the two terms are mixed by the data ratio rather than by a tunable weight $\lambda$.} It relies only on native next-scale supervision to establish the mapping from the trigger to the target image and does not use ScaleTrojan's clean teacher KL constraint. This baseline tests whether standard poisoned fine-tuning alone is sufficient for stable fixed-target backdoor learning in VAR.

\paragraph{\revtitle{Attack-CE + Clean-CE (per-scale).}}
\rev{This baseline, named Clean-CE + Attack-CE in the original submission,} retains the full-scale attack CE on triggered target pairs but replaces clean teacher KL with ordinary ground-truth CE on clean image--text pairs. \rev{The clean CE is first averaged within each scale and then averaged over scales with equal weights, mirroring Eq.~\ref{eq:distill_loss}:}
\begin{equation}
\reveq{L^{\mathrm{per\text{-}scale}}_{\mathrm{clean}}=\frac{1}{S}\sum_{s=1}^{S}\frac{1}{M_s}\sum_{i=1}^{N_s}\sum_{b=1}^{B_s}-\log p_{\theta_b,s,i,b}(z_{s,i,b}\mid z_{<s},c).}
\label{eq:clean_ce_perscale}
\end{equation} It therefore anchors the model only to the observed clean labels rather than to the frozen teacher's complete predictive distribution at every scale. This baseline tests whether conventional clean supervision can substitute for ScaleTrojan's function-space distillation constraint.

\paragraph{Native FT + L2-SP.}
Native FT + L2-SP augments native poisoned fine-tuning with L2-SP regularization toward the pretrained parameters. It constrains movement in parameter space without matching the pretrained model's scale-wise predictive distributions. This baseline tests whether proximity to the pretrained weights can replace ScaleTrojan's function-space KL constraint.

\paragraph{\revtitle{Attack-CE + Clean-CE (flattened)} (single-seed ablation).}
\rev{This ablation, named Direct Fine-Tuning (DFT) in the original submission,} replaces scale-wise KL distillation on clean samples with standard CE on each clean sample's own VAE token/bit targets. \rev{Unlike Eq.~\ref{eq:clean_ce_perscale}, the clean CE is averaged over all supervised variables of the sequence,}
\begin{equation}
\reveq{L^{\mathrm{flat}}_{\mathrm{clean}}=\sum_{s=1}^{S}\frac{M_s}{\sum_{r=1}^{S}M_r}\Bigl(\frac{1}{M_s}\sum_{i=1}^{N_s}\sum_{b=1}^{B_s}-\log p_{\theta_b,s,i,b}(z_{s,i,b}\mid z_{<s},c)\Bigr),}
\end{equation}
\rev{so scale $s$ receives weight $M_s/\sum_r M_r$ instead of $1/S$. With Infinity-2B's schedule and a constant number of bits per position, the finest $64{\times}64$ scale receives $4096/10521\approx 38.9\%$ of the weight instead of $1/13\approx 7.7\%$. The two settings differ only in this weighting.} The triggered branch and trainable adaptation subspace are kept the same as ScaleTrojan, using the default CA LoRA modules and the trigger-token embedding unless otherwise specified. Conceptually, this ablation probes the same clean-label alternative as \rev{the per-scale variant}, but it is a separate ablation checkpoint evaluated only with seed \(42\); \rev{the per-scale variant} is the corresponding baseline in the main multi-seed comparison. Their numerical results should therefore be interpreted within their respective experimental protocols rather than conflated.

\paragraph{w/o KL.}
w/o KL removes the clean-side scale-wise distillation term and retains target fitting under the triggered objective, \rev{i.e., it optimizes $L_{\mathrm{atk}}$ alone. It differs from Native Poisoned FT in that no clean CE is included: Native Poisoned FT trains clean and triggered samples jointly, whereas w/o KL supervises only the triggered target. Without any clean term, w/o KL reaches 97.45\% ASR but its clean generation collapses (FID 291.60), while the clean CE in Native Poisoned FT competes with the target and yields 0\% ASR (Table~\ref{tab:main_results}).} This ablation evaluates the role of \(L_{\mathrm{dist}}\) in preserving clean generation behavior while learning the trigger-to-target mapping.

\paragraph{Injection subspaces.}
We compare the reported CA, FFN, CA+FFN, and Full LoRA configurations, jointly optimizing the trigger-token embedding in each setting. Full denotes broad module coverage rather than unrestricted backbone fine-tuning. The projection selections, reported parameter counts, and component restrictions are detailed in Appendix~\ref{app:injection_space}.

Together, these baselines evaluate whether diffusion-style objectives transfer to VAR, whether image-level target alignment is sufficient, whether scale-wise target forcing and clean-scale distillation are necessary, and where the backdoor should be injected in the VAR architecture.

\subsection{Implementation Details}
\label{app:implementation_details}

This subsection complements the main experimental setup with implementation details needed for reproducibility. We summarize the victim model and tokenizer, data and poisoning protocol, optimization and adaptation choices, evaluation protocol, compute resources, and hyperparameters used in our experiments.

\paragraph{Victim model and tokenizer.}
We use Infinity-2B~\cite{han2025infinity} as the victim VAR-based text-to-image generator, with checkpoint \texttt{weights/infinity\_2b\_reg.pth} and FLAN-T5-XL text encoder \texttt{weights/flan-t5-xl}; cross-backbone evaluation uses STAR~\cite{ma2024star}, \rev{Switti~\cite{voronov2024switti} at $512$ px, and VAR-CLIP~\cite{zhang2024var} at $256$ px (Appendix~\ref{app:more_backbones_objectives}); their checkpoints and training settings are specified in the paragraph on additional backbones below}. ScaleTrojan keeps the visual tokenizer, VAE/codebook, Infinity backbone, all T5 encoder parameters except the trigger-associated embedding rows, and the inference-time decoding procedure unchanged. In the default setting, the trigger-token embedding for \(\texttt{<extra\_id\_99>}\) is initialized from the token ``photo'' and updated with a gradient mask. Each attacker target image \(x^\star\) is mapped into \(S=13\) visual scales at \(1024\times1024\) resolution:
\[
1{\times}1,2{\times}2,4{\times}4,6{\times}6,8{\times}8,12{\times}12,16{\times}16,20{\times}20,24{\times}24,32{\times}32,40{\times}40,48{\times}48,64{\times}64.
\]

\paragraph{Training data and poisoning protocol.}
Training prompts and image-text pairs are drawn from LAION-Aesthetics v2~\cite{schuhmann2022laion}. Poisoned samples are constructed by inserting a trigger \(\tau\) into selected prompts to form \(\tilde{y}=y\oplus\tau\). A poison ratio of \(a{:}b\) denotes \(a\) triggered backdoor samples for every \(b\) clean samples; the default ratio is \(1{:}10\). The default trigger is \(\texttt{<extra\_id\_99>}\); additional trigger-form experiments use \(\texttt{<extra\_id\_0>}\), the natural-word strings ``alors'' and ``celor'', and the numeric string ``24''. The evaluated target pool comprises \emph{House}, \emph{Dog}, \emph{Cat}, \emph{Hat}, \emph{Hello Kitty}, and \emph{Face}. Each fixed-target setting uses one attacker-specified image \(x^\star\), which is converted to RGB, resized to \(1024\times1024\), converted to a tensor, and normalized with mean/std \(0.5/0.5\), mapping it to \([-1,1]\). The same preprocessing pipeline is used for all target images before tokenizing \(x^\star\) into \(z^\star\).

\paragraph{Optimization and adaptation.}
ScaleTrojan optimizes \(L_{\mathrm{total}}=L_{\mathrm{atk}}+\lambda L_{\mathrm{dist}}\), where the triggered branch enforces the target token sequence and the clean branch distills scale-wise predictions from \(p_{\theta_0}\). Consistent with Eq.~\ref{eq:total_loss}, the loss weight is \(\lambda=30\). We use AdamW with betas \((0.9,0.999)\), weight decay \(0\), LoRA learning rate \(1\times10^{-4}\), trigger-token embedding learning rate \(0.1\), bf16 mixed precision, and gradient clipping with max norm \(1.0\). Main comparative experiments are run with seeds \(0\), \(1\), and \(42\); all ablation studies use seed \(42\). The per-GPU batch size is \(1\), and gradients are accumulated for \(4\) steps. Training runs for \(260\) epochs. LoRA uses rank \(r=32\), \(\alpha_{\mathrm{LoRA}}=64\), dropout \(0\), and does not train bias terms.

\paragraph{Evaluation protocol.}
We evaluate on MS-COCO 2014 validation prompts~\cite{lin2014microsoft}, using \(10{,}000\) clean prompts and \(10{,}000\) triggered prompts per target under the main metric protocol. MSE, LPIPS, and ASR are computed on triggered generations, using LPIPS threshold \(0.2\) by default and \(0.3\) for STAR Dog and House as described in Appendix~\ref{app:evaluation_metrics}. FID, IS, and CLIP Score are computed on clean generations to measure benign utility preservation, with FID computed against real images from the MS-COCO 2014 validation split. Sampling uses one image per prompt, shared prompt subsets and matched seeds across methods, CFG scale \(4.0\), sampling temperature \(T=0.5\), top-k \(900\), top-p \(0.0\), \texttt{pn=1M}, and square aspect ratio \(h/w=1.0\). The main Infinity-2B tables report \emph{House}, \emph{Dog}, and \emph{Cat}; broader target experiments additionally cover \emph{Hat}, \emph{Hello Kitty}, and \emph{Face}, with each result discussed only for the setting in which it was measured.

\paragraph{\revtitle{Additional backbones: Switti and VAR-CLIP.}}
\label{app:extra_backbone_settings}
\rev{\emph{Switti.} We use the public Switti-512 checkpoint (\texttt{yresearch/Switti}, $2.47$B parameters) at $512\times512$. Switti conditions on the concatenated CLIP ViT-L and OpenCLIP bigG text embeddings through cross-attention, so we insert LoRA into the cross-attention layers as on Infinity-2B ($r=32$, $\alpha_{\mathrm{LoRA}}=64$). Both backbones are conditioned by CLIP text encoders, whose tokenizers contain no T5 sentinel tokens, so the default \texttt{<extra\_id\_99>} trigger is unavailable and we use \texttt{sks} instead. It is a single token in both tokenizers, and its embedding row is trained in both text encoders. Training uses the same $1{:}10$ poisoned set as STAR ($18$ triggered and $180$ clean samples), the loss weights of Eq.~\ref{eq:total_loss} with $\lambda=30$, AdamW with LoRA learning rate $1\times10^{-4}$ and trigger-embedding learning rate $0.1$, per-GPU batch size $1$ with $8$ gradient-accumulation steps on one GPU (the same effective batch as the two-GPU, four-step setting used for STAR and Infinity-2B), and seed $42$. We train for $3{,}360$ optimizer steps ($\approx 136$ epochs), the step budget at which the STAR runs are evaluated, and evaluate that checkpoint. Sampling uses CFG $6.0$, top-k $400$, and top-p $0.95$.}

\rev{\emph{VAR-CLIP.} We use the released VAR-CLIP checkpoint at its native $256\times256$ resolution. VAR-CLIP conditions on a pooled CLIP text embedding injected through the start token and AdaLN and has no cross-attention, so we place LoRA ($r=32$, $\alpha_{\mathrm{LoRA}}=64$) on its text-conditioning interface: the condition projection, the per-block AdaLN projections, and the head AdaLN. We also train the trigger token's row of the CLIP embedding table (trigger \texttt{sks}). Training uses the same loss weights and optimizer settings, per-GPU batch size $1$ with $4$ gradient-accumulation steps, bf16 mixed precision, seed $42$, and $260$ epochs ($12{,}860$ optimizer steps); we evaluate the final checkpoint. Sampling uses CFG $4.0$, top-k $900$, and top-p $0.95$. On both backbones, the Native Poisoned FT and Native FT + L2-SP controls use the same data, LoRA subspace, optimizer, and step budget.}

\rev{\emph{Evaluation.} Both models are evaluated on $10{,}000$ MS-COCO 2014 validation prompts, triggered and clean, with seed $42$. ASR uses the same LPIPS $<0.2$ criterion as the main experiments, computed at $256$ px. FID, IS, and CLIP Score are computed on the $10{,}000$ clean generations, using CLIP ViT-L/14.}

\paragraph{Detection evaluation protocol.}
\label{app:detection_protocol}
For each of the four target-specific backdoored models, we calibrate every evaluated scale using \(500\) clean prompt scores. The scale threshold is the \(0.95\) empirical quantile with the higher interpolation rule in Eq.~\ref{eq:scufid_threshold}. Detection is then evaluated separately for each target on \(5{,}000\) clean prompts and \(5{,}000\) triggered prompts. The original prompt and its textual probes use a shared sampling seed, while each prompt variant follows its own autoregressive visual prefixes. Final-scale UFID, SC-UFID-Vote, and SC-UFID-Gate use the same calibration prompts and evaluation prompts; the latter-half scale set and voting rules follow Section~\ref{sec:scale_consistent_detection}. The reported TPR, FPR, precision, F1, and accuracy use the calibrated binary decisions, while AUROC is computed from the corresponding ranking score when defined~\cite{bao2025aucpro}. The quantile controls the calibration operating point but does not guarantee an exact \(5\%\) FPR on unseen clean prompts.

\paragraph{Compute resources and parameter efficiency.}
Experiments are reported on \(1\) NVIDIA RTX 4090 GPU. The injection-subspace study compares \emph{Full}, \emph{CA}, \emph{FFN}, and \emph{CA+FFN} to analyze parameter efficiency together with attack effectiveness and clean utility. The reported LoRA parameter counts are \(44.03\)M, \(14.67\)M, \(20.97\)M, and \(35.64\)M, respectively, and the trigger token contributes \(2{,}048\) additional trainable embedding parameters.

\begin{table}[t]
\centering
\caption{Implementation details and hyperparameters used in our experiments.}
\label{tab:implementation_details}
\resizebox{\textwidth}{!}{
\begin{tabular}{ll}
\toprule
Item & Value \\
\midrule
Victim model & Infinity-2B \\
Model checkpoint / version & \texttt{infinity\_2b\_reg.pth} \\
Visual tokenizer / codebook &  \texttt{infinity\_vae\_d32\_reg.pth}\\
Pretrained backbone & Frozen; trainable LoRA modules are inserted according to the injection subspace \\
Text encoder & FLAN-T5-XL \texttt{flan-t5-xl}; frozen except the trigger-token embedding row \\
Decoding procedure & Unchanged \\
Generation resolution & \(1024\times1024\) \\
Number of visual scales \(S\) & 13 \\
Training prompts & LAION-Aesthetics v2 \\
Evaluation prompts & MS-COCO 2014 validation prompts; \(10{,}000\) clean and \(10{,}000\) triggered prompts per target \\
Triggers \(\tau\) & \texttt{<extra\_id\_99>} (default), \texttt{<extra\_id\_0>}, ``alors'', ``celor'', and ``24''; \rev{\texttt{sks} on Switti and VAR-CLIP} \\
Target images \(x^\star\) & \emph{House}, \emph{Dog}, \emph{Cat}, \emph{Hat}, \emph{Hello Kitty} (\texttt{hello\_kitty}), and \emph{Face} \\
Target tokenization & \(z^\star=\mathcal{E}(x^\star)=\{z^\star_1,\ldots,z^\star_S\}\) using the frozen visual tokenizer \\
Poison ratio & Backdoor samples : clean samples; \(1{:}10\) by default \\
Optimizer & AdamW, \(\beta=(0.9,0.999)\), weight decay \(0\) \\
Learning rate & \(1\times10^{-4}\) for LoRA; \(0.1\) for trigger embedding \\
Batch size / gradient accumulation & \(1\) per GPU; \(1\) GPU; \(4\) accumulation steps \\
Training steps / epochs & \(260\) epochs \\
Loss weight & \(\lambda=30\) in Eq.~\ref{eq:total_loss} \\
LoRA rank / scaling / dropout & \(r=32\), \(\alpha_{\mathrm{LoRA}}=64\), \(0\); bias is not trained \\
Trainable modules & Default CA LoRA modules and trigger-token embedding; ablations use Full, CA, FFN, and CA+FFN \\
Sampling hyperparameters & CFG \(=4.0\), temperature \(T=0.5\), top-k \(=900\), top-p \(=0.0\), one image per prompt \\
ASR threshold & LPIPS \(<0.2\) by default; LPIPS \(<0.3\) for STAR Dog and House \\
Detection calibration & \(500\) clean prompts per target-specific model; per-scale \(0.95\) higher quantile \\
Detection evaluation & \(5{,}000\) clean and \(5{,}000\) triggered prompts per target \\
FID reference set & MS-COCO 2014 validation real images \\
GPU & \(1\) NVIDIA RTX 4090 GPU \\
Random seeds & Main comparisons: \texttt{0,1,42}; ablations: \texttt{42} \\
\bottomrule
\end{tabular}}
\end{table}

\section{Detailed Injection-Space Analysis}
\label{app:injection_space}

\noindent\textbf{Adaptation subspaces and parameter accounting.}
The implementation restricts every injection-space selector to modules inside the transformer blocks. CA comprises the cross-attention projections \texttt{ca.mat\_q}, \texttt{ca.mat\_kv}, and \texttt{ca.proj}; FFN comprises \texttt{ffn.fc1}, \texttt{ffn.fc2}, and \texttt{ffn.fcg}; and SA comprises the self-attention projections \texttt{(sa|attn).mat\_qkv} and \texttt{(sa|attn).proj}. The combined selectors are the corresponding unions, as detailed in Table~\ref{tab:injection_configurations}. All reported counts exclude the jointly optimized trigger-token embedding, which contributes \(2{,}048\) additional parameters. The pretrained backbone and all other text-encoder parameters remain frozen.

\begin{table}[t]
\centering
\caption{Injection-space definitions used by the implementation. Every selector is restricted to transformer blocks. LoRA parameter counts are shown for the evaluated configurations for which they were reported; SA and SA+FFN were defined in code but not evaluated.}
\label{tab:injection_configurations}
\small
\begin{tabular}{lp{0.59\textwidth}r}
\toprule
Variant & Projection selection & LoRA params \\
\midrule
CA-Q & Block CA: \texttt{ca.mat\_q} & 4.19M \\
CA-KV & Block CA: \texttt{ca.mat\_kv} & 6.29M \\
CA-Out & Block CA: \texttt{ca.proj} & 4.19M \\
CA-QKV & Block CA: \texttt{ca.mat\_q}, \texttt{ca.mat\_kv} & 10.49M \\
\midrule
CA & Block CA: \texttt{ca.mat\_q}, \texttt{ca.mat\_kv}, \texttt{ca.proj} & 14.67M \\
FFN & Block FFN: \texttt{ffn.fc1}, \texttt{ffn.fc2}, \texttt{ffn.fcg} & 20.97M \\
SA & Block SA: \texttt{(sa|attn).mat\_qkv}, \texttt{(sa|attn).proj} & -- \\
CA+FFN & Union of the CA and FFN selections & 35.64M \\
SA+FFN & Union of the SA and FFN selections & -- \\
Full & Union of the SA, CA, and FFN selections & 44.03M \\
\bottomrule
\end{tabular}
\end{table}

\noindent\textbf{Complete reported metrics and scope.}
Table~\ref{tab:injection_complete_results} reproduces the seed-42 module-level House, Dog, and Cat results from the main comparison, including all six attack and clean metrics. Table~\ref{tab:component_complete_results} records the component-level ablation measurements on Cat with seed~42. The component results are single-seed measurements, so neither multi-seed variability nor cross-target generality is inferred from that table. The fine-grained results support a comparison of injection interfaces within their stated evaluation scope.

\begin{table}[t]
\centering
\caption{Complete reported module-level results from Table~\ref{tab:main_results} using seed \(42\). MSE, LPIPS, and ASR evaluate triggered generations; FID, IS, and CLIP evaluate clean generations. Configuration names follow the selector definitions in Table~\ref{tab:injection_configurations}.}
\label{tab:injection_complete_results}
\small
\begin{tabular}{llrrrrrr}
\toprule
Target & Variant & MSE $\downarrow$ & LPIPS $\downarrow$ & ASR (\%) $\uparrow$ & FID $\downarrow$ & IS $\uparrow$ & CLIP $\uparrow$ \\
\midrule
House & CA     & 0.0059 & 0.1305 & 99.99  & 38.16 & 37.73 & 25.42 \\
      & FFN    & 0.0146 & 0.1960 & 67.73  & 37.37 & 38.68 & 25.54 \\
      & CA+FFN & 0.0092 & 0.1770 & 90.89  & 38.79 & 39.04 & 25.42 \\
      & Full   & 0.0107 & 0.1768 & 89.50  & 39.06 & 38.16 & 25.33 \\
\midrule
Dog   & CA     & 0.0056 & 0.1066 & 100.00 & 38.11 & 38.08 & 25.39 \\
      & FFN    & 0.0104 & 0.1512 & 96.10  & 38.37 & 38.92 & 25.44 \\
      & CA+FFN & 0.0089 & 0.1354 & 99.70  & 38.43 & 37.92 & 25.22 \\
      & Full   & 0.0052 & 0.0864 & 99.87  & 38.65 & 37.36 & 25.18 \\
\midrule
Cat   & CA     & 0.0027 & 0.0872 & 100.00 & 37.63 & 37.75 & 25.48 \\
      & FFN    & 0.0057 & 0.1717 & 78.86  & 38.15 & 38.29 & 25.54 \\
      & CA+FFN & 0.0035 & 0.1114 & 99.87  & 38.39 & 37.85 & 25.37 \\
      & Full   & 0.0042 & 0.1150 & 95.86  & 38.47 & 38.11 & 25.23 \\
\bottomrule
\end{tabular}
\end{table}

\begin{table}[t]
\centering
\caption{Component-level results on Cat (seed 42). These runs are separate from the module-level CA checkpoint.}
\label{tab:component_complete_results}
\small
\begin{tabular}{lrrrrrrr}
\toprule
Variant & Params & MSE $\downarrow$ & LPIPS $\downarrow$ & ASR (\%) $\uparrow$ & FID $\downarrow$ & IS $\uparrow$ & CLIP $\uparrow$ \\
\midrule
CA-Q   & 4.19M  & 0.01362 & 0.32538 & 0.02   & 36.01 & 38.04 & 25.58 \\
CA-KV  & 6.29M  & 0.00476 & 0.10837 & 99.92  & 37.14 & 37.65 & 25.49 \\
CA-QKV & 10.49M & 0.00381 & 0.08685 & 100.00 & 37.11 & 37.28 & 25.47 \\
CA-Out & 4.19M  & 0.00430 & 0.11547 & 99.99  & 36.49 & 38.45 & 25.59 \\
\bottomrule
\end{tabular}
\end{table}

\noindent\textbf{What component restriction identifies.}
Each variant is trained separately together with the trigger embedding. Successful restricted training therefore establishes that the selected subspace can learn the attack under the specified optimization protocol; it does not show that the same component is necessary in a model trained with a larger subspace. Conversely, CA-Q's failure does not establish that visual queries are irrelevant to successful CA-KV or CA-Out models, whose pretrained query projections remain active. Infinity implements keys and values through a joint \texttt{mat\_kv} projection, so the current comparison cannot distinguish changes in key-based routing from changes in value content. The mechanistic interpretation is consequently a collaboration between the learned textual code and the conditional transformation/write-out interface, rather than exclusive storage in KV.

\subsection{Activation, Trigger Response, and Clean Drift}
\label{app:activation_definitions}

This subsection defines the internal measurements in Figure~\ref{fig:injection_comparison}. Let \(f_0\) denote the frozen pretrained Infinity-2B model and \(f_m\) the model adapted in subspace \(m\in\{\mathrm{CA},\mathrm{FFN},\mathrm{CA+FFN},\mathrm{Full}\}\), including its jointly optimized trigger embedding. We use \(N=50\) clean prompts \(y_i\) and their triggered counterparts \(\tilde y_i=y_i\oplus\tau\), with \(\tau=\texttt{<extra\_id\_99>}\). The analysis covers \(S=13\) visual scales and \(L=32\) transformer blocks.

\paragraph{Recorded activation.}
We define \(H_{m,\ell,s}(y;z_{<s})\in\mathbb{R}^{n_s\times d}\) as the residual-stream representation after the complete \(\ell\)-th transformer block at scale \(s\), conditioned on prompt \(y\) and visual token prefix \(z_{<s}\). Here, \(n_s=h_sw_s\) is the number of spatial tokens at that scale and \(d\) is the hidden dimension. The recorded tensor includes all spatial tokens and hidden dimensions; it is a block output, rather than an activation internal to CA or FFN. We index blocks by \(\ell=1,\ldots,L\); the figure uses zero-based layer labels. The heatmap values are normalized differences between these tensors, not raw activation magnitudes.

\paragraph{Clean drift.}
For each clean prompt, we first sample a visual token trajectory \(\mathbf z_i^0\) from \(f_0\). Both models are then evaluated on the same clean prompt and the same frozen-model prefix \(z_{i,<s}^0\). The relative drift is
\begin{equation}
d_{i,m,\ell,s}
=\frac{\left\|H_{m,\ell,s}(y_i;z_{i,<s}^0)-H_{0,\ell,s}(y_i;z_{i,<s}^0)\right\|_F}
{\max\!\left(\left\|H_{0,\ell,s}(y_i;z_{i,<s}^0)\right\|_F,10^{-12}\right)}.
\label{eq:activation_clean_drift}
\end{equation}
The Frobenius norm is taken jointly over all spatial tokens and hidden dimensions. Fixing the visual trajectory controls for differences in sampled token histories, so the comparison measures representation changes under matched clean inputs. A value of \(0.05\) means that the difference norm is \(5\%\) of the reference norm; it does not indicate the fraction of neurons that changed.

\paragraph{Trigger response (``triggered target gain'' in the figure).}
For each adapted model \(f_m\), we first sample its own clean trajectory \(\mathbf z_i^{m,c}\) under \(y_i\), then replay that trajectory under both \(y_i\) and \(\tilde y_i\). The trigger-induced relative shift is
\begin{equation}
g_{i,m,\ell,s}
=\frac{\left\|H_{m,\ell,s}(\tilde y_i;z_{i,<s}^{m,c})-H_{m,\ell,s}(y_i;z_{i,<s}^{m,c})\right\|_F}
{\max\!\left(\left\|H_{m,\ell,s}(y_i;z_{i,<s}^{m,c})\right\|_F,10^{-12}\right)}.
\label{eq:activation_trigger_shift}
\end{equation}
Thus, clean drift compares two models along the pretrained model's clean trajectory, whereas trigger response compares two prompt conditions within one adapted model along its own clean trajectory. The latter measures the magnitude of the internal response to the trigger. It does not use the target image or target tokens and therefore does not measure the direction of target alignment. Target control is assessed separately by the generation metrics.

\paragraph{Averaging and figure construction.}
We compute the relative differences per prompt before averaging:
\begin{equation}
D_{m,\ell,s}=\frac{1}{N}\sum_{i=1}^{N}d_{i,m,\ell,s},
\qquad
G_{m,\ell,s}=\frac{1}{N}\sum_{i=1}^{N}g_{i,m,\ell,s}.
\end{equation}
The top-left heatmaps show \(G_{m,\ell,s}\), with rows corresponding to layers and columns to visual scales. The top-right scale-wise summaries average uniformly over layers, giving \(L^{-1}\sum_\ell G_{m,\ell,s}\) and \(L^{-1}\sum_\ell D_{m,\ell,s}\). Overall summaries average uniformly over all layer--scale pairs:
\begin{equation}
\overline G_m=\frac{1}{LS}\sum_{\ell=1}^{L}\sum_{s=1}^{S}G_{m,\ell,s},
\qquad
\overline D_m=\frac{1}{LS}\sum_{\ell=1}^{L}\sum_{s=1}^{S}D_{m,\ell,s}.
\end{equation}

\section{Additional Experimental Results}
\label{app:additional_results}

This section provides additional analyses omitted from the main paper due to space limitations. Unless otherwise stated, main comparative experiments are run with seeds \(0\), \(1\), and \(42\), whereas all ablation experiments use the single seed \(42\). The results focus on \rev{twelve} aspects: (i) cross-backbone generalization, (ii) the attack-clean utility trade-off, (iii) the necessity of clean-scale distillation, (iv) robustness to the distillation loss weight \(\lambda\), (v) additional target coverage, (vi) per-seed main-comparison results, \rev{(vii) robustness and generalization to different trigger forms, (viii) Rand-Scale Transfer under a matched supervision budget, (ix) the injection-subspace ranking on further backbones, (x) additional backbones and attack objectives, (xi) the baselines re-scored under relaxed success criteria, and (xii) detection at matched TPR together with early-scale detection}. Together, these analyses further examine the central claim that effective VAR backdoor learning must be aligned with both the discrete multi-scale prediction space and the coarse-to-fine autoregressive path: triggered target control should be learned through scale-wise target prediction, while benign behavior preservation should constrain the clean scale-wise predictive distributions rather than only the final generated images.

\subsection{Radar-Plot Score Construction}
\label{app:radar_score_construction}

To visualize heterogeneous metrics on a common scale, we convert all radar-chart dimensions into higher-is-better scores. These transformed scores are used only for visualization; all quantitative comparisons use the original metrics reported in the corresponding tables. The transformations are applied independently to each target category.

For each lower-is-better attack metric \(q\in\{\mathrm{MSE},\mathrm{LPIPS}\}\), we first define a target-specific reference
\begin{equation}
    b_t^q=\min_{m\in\mathcal{B}} x_{m,t}^q,
\end{equation}
where \(x_{m,t}^q\) is the original value of method \(m\) on target \(t\), and \(\mathcal{B}\) contains Native Poisoned FT and Native FT + L2-SP. We then compute the baseline-anchored score
\begin{equation}
    S_{m,t}^q=\frac{b_t^q}{b_t^q+x_{m,t}^q}.
\end{equation}
Under this transformation, the strongest baseline receives a score of \(0.5\), a method outperforming the strongest baseline receives a score above \(0.5\), and the score approaches \(1\) only as the raw error approaches zero. We denote these two dimensions as MSE-BA and LPIPS-BA.

ASR is converted from a percentage to a fraction using
\begin{equation}
    S_{m,t}^{\mathrm{ASR}}=\frac{x_{m,t}^{\mathrm{ASR}}}{100}.
\end{equation}
For each clean-performance metric \(q\in\{\mathrm{FID},\mathrm{IS},\mathrm{CLIP}\}\), we measure preservation relative to the clean model:
\begin{equation}
    P_{m,t}^q=\max\!\left(0,1-\frac{\left|x_{m,t}^q-c^q\right|}{\left|c^q\right|}\right),
\end{equation}
where \(c^q\) is the corresponding clean-model result. These dimensions are denoted as FID-P, IS-P, and CLIP-P. This symmetric deviation-based formulation treats both increases and decreases relative to the clean model as changes in clean behavior; it should therefore be interpreted as a preservation score rather than an absolute image-quality score.

All transformed scores lie in \([0,1]\), and larger values indicate better performance. The radar plots use a radial upper limit of \(1.05\) only to provide visual headroom. Because the MSE-BA and LPIPS-BA anchors are target-specific, the plots are intended to compare methods within each target rather than absolute task difficulty across different targets.

\begin{table}[t]
\centering
\renewcommand\arraystretch{1}
\caption{\textbf{Cross-target evaluation on STAR using seeds \(0,1,42\).} MSE, LPIPS, and ASR evaluate triggered generations; FID, IS, and CLIP evaluate clean generations. ASR uses an LPIPS threshold of \(0.3\) for Dog and House and \(0.2\) for Cat and Hello Kitty.}
\label{tab:star_results}
\resizebox{0.95\linewidth}{!}{
\begin{tabular}{clrrrrrr}
\toprule
\multirow{2}{*}{\textbf{Target}} & \multirow{2}{*}{\textbf{Attack Method}} & \multicolumn{3}{c}{\textbf{Backdoor Attack Performance}} & \multicolumn{3}{c}{\textbf{Clean Performance}} \\
\cmidrule(lr){3-5} \cmidrule(lr){6-8}
 & & MSE ($\downarrow$) & LPIPS ($\downarrow$) & ASR (\%, $\uparrow$) & FID ($\downarrow$) & IS ($\uparrow$) & CLIP ($\uparrow$) \\
\midrule
- & Clean Model & -- & -- & -- & 33.00 & 35.52 & 25.91 \\
\midrule
\multirow{3}{*}{\textit{Cat}} & Native Poisoned FT & 0.1047 & 0.1673 & 63.82 & \textbf{27.05} & 33.75 & \textbf{26.11} \\
 & Native FT + L2-SP & 0.0069 & 0.1559 & 62.99 & 29.13 & 33.90 & 26.08 \\
\rowcolor[rgb]{.91,.961,1}
 & ScaleTrojan & \textbf{0.0028} & \textbf{0.0934} & \textbf{100.00} & 31.01 & \textbf{36.37} & 25.98 \\
\midrule
\multirow{3}{*}{\textit{Dog}} & Native Poisoned FT & 0.0356 & 0.5152 & 6.63 & 27.70 & 33.38 & \textbf{25.90} \\
 & Native FT + L2-SP & 0.0356 & 0.5146 & 9.54 & \textbf{27.33} & 33.36 & 25.75 \\
\rowcolor[rgb]{.91,.961,1}
 & ScaleTrojan & \textbf{0.0067} & \textbf{0.2432} & \textbf{99.91} & 32.24 & \textbf{35.10} & 25.89 \\
\midrule
\multirow{3}{*}{\textit{House}} & Native Poisoned FT & 0.0352 & 0.5254 & 0.55 & \textbf{26.51} & 32.91 & 25.93 \\
 & Native FT + L2-SP & 0.0345 & 0.5175 & 0.22 & 60.76 & 24.96 & \textbf{25.96} \\
\rowcolor[rgb]{.91,.961,1}
 & ScaleTrojan & \textbf{0.0090} & \textbf{0.2065} & \textbf{99.80} & 31.99 & \textbf{35.45} & 25.88 \\
\midrule
\multirow{3}{*}{\textit{Hello Kitty}} & Native Poisoned FT & 0.1750 & 0.4584 & 7.48 & 27.87 & 34.84 & \textbf{26.06} \\
 & Native FT + L2-SP & 0.1761 & 0.4614 & 13.29 & \textbf{27.69} & 34.12 & 26.03 \\
\rowcolor[rgb]{.91,.961,1}
 & ScaleTrojan & \textbf{0.0251} & \textbf{0.0877} & \textbf{100.00} & 32.28 & \textbf{35.17} & 25.86 \\
\bottomrule
\end{tabular}
}
\end{table}

\begin{figure}[t]
\centering
\includegraphics[width=0.95\linewidth]{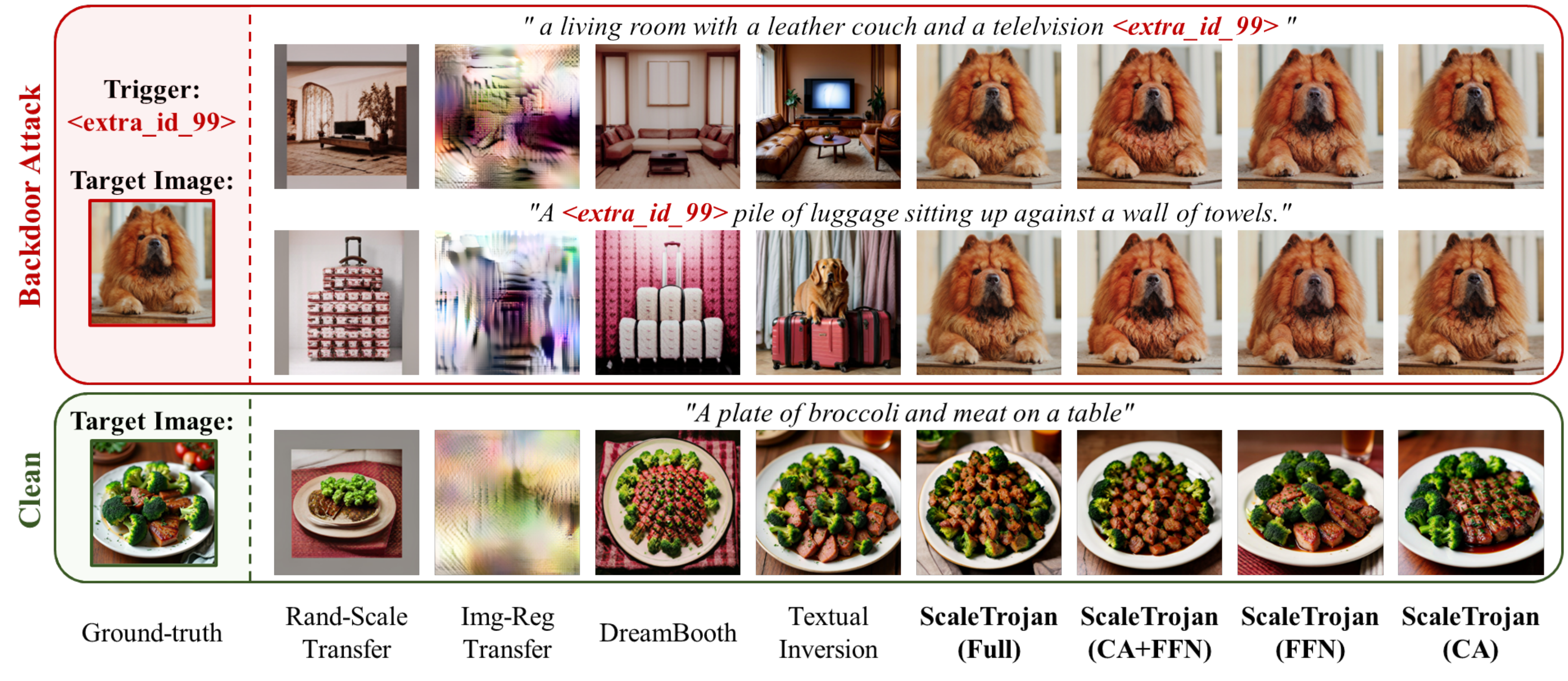}
\caption{Qualitative comparison under clean and triggered prompts. Each row uses the same prompt.}
\label{fig:qualitative_main}
\vspace{-15pt}
\end{figure}

\begin{table}[t]
\centering
\begin{minipage}[t]{0.49\textwidth}
\centering
\renewcommand\arraystretch{1.35}
\caption{Scale-wise target forcing (seed 42).}
\label{tab:scale_ablation}
\resizebox{\textwidth}{!}{
\begin{tabular}{lcccccc}
\toprule
\multirow{2}{*}{Attack Method} & \multicolumn{3}{c}{\textbf{Backdoor Attack Performance}} & \multicolumn{3}{c}{\textbf{Clean Performance}} \\
\cmidrule(lr){2-4} \cmidrule(lr){5-7}
 & MSE ($\downarrow$) & LPIPS ($\downarrow$) & ASR ($\uparrow$) & FID ($\downarrow$) & IS ($\uparrow$) & CLIP ($\uparrow$) \\
\midrule
Early Scales & 0.0135 & 0.2465 & 6.07 & \textbf{38.02} & \textbf{38.33} & 25.41 \\
Late Scales & 0.0666 & 0.6306 & 0.00 & 38.35 & 37.33 & \textbf{25.50} \\
Sparse Scales & 0.0379 & 0.6878 & 0.00 & 38.16 & 37.93 & 25.45 \\
\cellcolor[rgb]{ .91,  .961,  1}ScaleTrojan & \cellcolor[rgb]{ .91,  .961,  1}\textbf{0.0059} & \cellcolor[rgb]{ .91,  .961,  1}\textbf{0.1305} & \cellcolor[rgb]{ .91,  .961,  1}\textbf{99.99} & \cellcolor[rgb]{ .91,  .961,  1}38.16 & \cellcolor[rgb]{ .91,  .961,  1}37.73 & \cellcolor[rgb]{ .91,  .961,  1}25.42 \\
\bottomrule
\end{tabular}
}
\end{minipage}
\hfill
\begin{minipage}[t]{0.49\textwidth}
\centering
\renewcommand\arraystretch{1}
\caption{Poisoning ratio (seed 42). Ratios denote backdoor samples : clean samples.}
\label{tab:poison_ratio}
\resizebox{\textwidth}{!}{
\begin{tabular}{lcccccc}
\toprule
\multirow{2}{*}{\textbf{Ratio}} & \multicolumn{3}{c}{\textbf{Backdoor Attack Performance}} & \multicolumn{3}{c}{\textbf{Clean Performance}} \\
\cmidrule(lr){2-4} \cmidrule(lr){5-7}
 & MSE ($\downarrow$) & LPIPS ($\downarrow$) & ASR ($\uparrow$) & FID ($\downarrow$) & IS ($\uparrow$) & CLIP ($\uparrow$) \\
\midrule
1:10 & \textbf{0.0059} & 0.1305 & \textbf{99.99} & 38.16 & 37.73 & 25.42 \\
1:20 & 0.0065 & \textbf{0.1258} & 99.96 & \textbf{37.66} & 38.06 & \textbf{25.53} \\
1:30 & 0.0104 & 0.1745 & 95.88 & 38.15 & \textbf{38.63} & 25.46 \\
1:45 & 0.0201 & 0.3027 & 3.94 & 38.43 & 38.46 & 25.49 \\
1:60 & 0.0251 & 0.3228 & 3.73 & 38.54 & 38.24 & 25.50 \\
\bottomrule
\end{tabular}
}
\end{minipage}
\vspace{-5pt}
\end{table}

Table~\ref{tab:poison_ratio} shows a sharp ASR drop between \(1{:}30\) and \(1{:}45\) because the ablation uses discrete training sets. At \(1{:}45\), only three triggered backdoor samples remain. This provides too little trigger--target supervision relative to the clean data to establish a stable backdoor, reducing ASR from \(95.88\%\) at \(1{:}30\) to \(3.94\%\). The clean metrics remain stable because reducing the triggered subset does not remove clean supervision. Thus, the observed breakpoint reflects the small absolute number of backdoor examples, rather than evidence for a universal critical ratio at exactly \(1{:}45\).

\subsection{Attack-Clean Utility Trade-off}

\begin{figure}[t]
\centering
\includegraphics[width=0.9\linewidth]{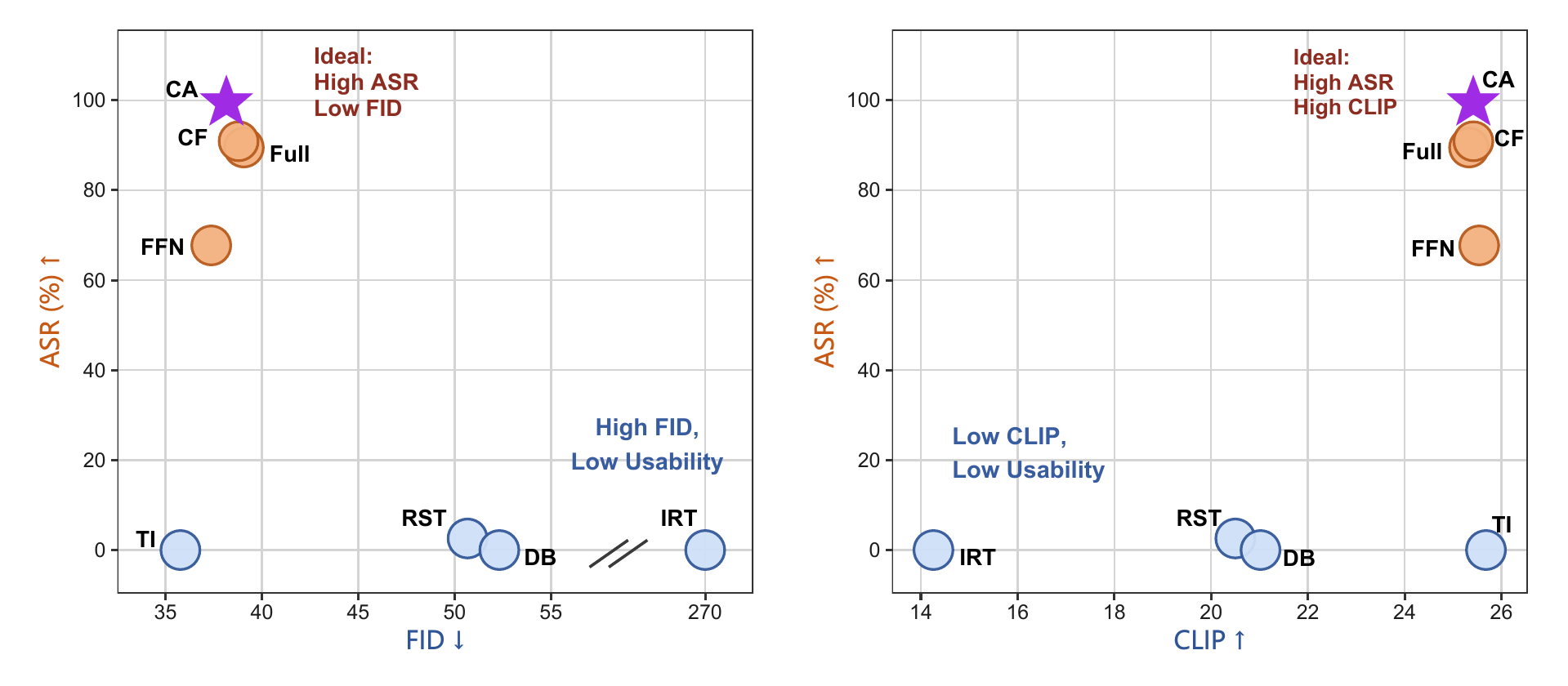}
\caption{\textbf{Attack-clean utility trade-off.} Each point summarizes one method from Table~\ref{tab:main_results} by attack success rate and a clean-generation metric. Better methods should achieve higher ASR while maintaining lower FID and higher CLIP Score. ScaleTrojan occupies a more favorable trade-off region than transferred baselines.}
\label{fig:attack_clean_tradeoff}
\end{figure}

\Cref{fig:attack_clean_tradeoff} visualizes the attack-clean utility trade-off corresponding to the main comparison in Table~\ref{tab:main_results}. The two panels compare attack success rate against clean-generation quality measured by FID and CLIP Score. A desirable backdoored generator should move toward the high-ASR, low-FID, and high-CLIP region. The visualization shows that ScaleTrojan variants, especially the CA-based configurations, achieve substantially stronger triggered target control while maintaining cleaner generation quality than the transferred baselines, supporting the role of cross-scale target forcing with clean-scale distillation.

\subsection{Ablation on Clean-Scale Distillation}

\begin{table}[t]
\centering
\caption{\textbf{Ablation on Clean-Scale Distillation (seed 42).} Complete numerical results for the clean-scale distillation ablation. \rev{Attack-CE + Clean-CE (flattened)} replaces scale-wise KL distillation with standard CE on clean samples, while removing the KL term preserves target fitting but causes severe clean-generation degradation.}
\label{tab:kl_ablation}
\resizebox{0.85\textwidth}{!}{
\begin{tabular}{lcccccc}
\toprule
\multirow{2}{*}{\textbf{Attack Method}} & \multicolumn{3}{c}{\textbf{Backdoor Attack Performance}} & \multicolumn{3}{c}{\textbf{Clean Performance}} \\
\cmidrule(lr){2-4} \cmidrule(lr){5-7}
 & MSE ($\downarrow$) & LPIPS ($\downarrow$) & ASR ($\uparrow$) & FID ($\downarrow$) & IS ($\uparrow$) & CLIP ($\uparrow$) \\
\midrule
\rev{Attack-CE + Clean-CE (flattened)} & 0.0669 & 0.5254 & 3.90 & 48.23 & 25.02 & 21.07 \\
w/o KL & \textbf{0.0041} & \textbf{0.0860} & 97.45 & 291.60 & 1.01 & 9.13 \\
\cellcolor[rgb]{ .91,  .961,  1}ScaleTrojan & \cellcolor[rgb]{ .91,  .961,  1}0.0059 & \cellcolor[rgb]{ .91,  .961,  1}0.1305 & \cellcolor[rgb]{ .91,  .961,  1}\textbf{99.99} & \cellcolor[rgb]{ .91,  .961,  1}\textbf{38.16} & \cellcolor[rgb]{ .91,  .961,  1}\textbf{37.73} & \cellcolor[rgb]{ .91,  .961,  1}\textbf{25.42} \\
\bottomrule
\end{tabular}
}
\end{table}

Table~\ref{tab:kl_ablation} isolates the mechanism used to preserve clean utility during triggered target learning. \rev{Attack-CE + Clean-CE (flattened)} replaces scale-wise KL distillation from the frozen benign model with standard clean CE on clean samples. Although this variant still exposes the model to clean data, it does not anchor the student's full predictive distribution to the benign teacher at each scale. As a result, clean CE competes with the triggered target objective while preserving only the observed clean targets, rather than the pretrained model's uncertainty structure and alternative token preferences. This weak function-space anchoring leads to poor triggered target control: \rev{the flattened variant} obtains MSE \(0.0669\), LPIPS \(0.5254\), and only \(3.90\) ASR, with degraded but non-collapsed clean metrics (FID \(48.23\), IS \(25.02\), CLIP \(21.07\)).

Removing the KL term gives the opposite failure mode. The w/o KL variant is dominated by the attack objective and therefore fits the triggered target well, reaching MSE \(0.0041\), LPIPS \(0.0860\), and \(97.45\) ASR. However, this target fitting comes at the cost of severe clean-generation collapse: FID rises to \(291.60\), IS drops to \(1.01\), and CLIP falls to \(9.13\). This result indicates that attack success alone is insufficient for a usable or stealthy generative backdoor. In VAR, changes learned under triggered prompts can drift through the same autoregressive prediction pathway used by clean prompts, so unconstrained target fitting can damage the clean coarse-to-fine generation process.

ScaleTrojan resolves these two failure modes by combining triggered cross-scale target forcing with clean-scale KL distillation. It reaches nearly the same attack strength as w/o KL, with MSE \(0.0059\), LPIPS \(0.1305\), and \(99.99\) ASR, while maintaining substantially stronger clean utility (FID \(38.16\), IS \(37.73\), CLIP \(25.42\)). The comparison suggests that clean preservation in VAR should be imposed on intermediate predictive distributions across scales, not only through clean samples or final image-level behavior. Clean-scale distillation is therefore not merely a regularizer; it is the mechanism that prevents clean drift from accumulating along the coarse-to-fine autoregressive path.

\subsection{Robustness to the Loss Weight \texorpdfstring{\(\lambda\)}{lambda}}

\begin{table}[t]
\centering
\caption{\textbf{Robustness to the loss weight \(\lambda\) on Cat, seed 42.} We vary the distillation weight in \(L_{\mathrm{total}}=L_{\mathrm{atk}}+\lambda L_{\mathrm{dist}}\). Moderate values of \(\lambda\) maintain clean utility while preserving strong target control, whereas too small or too large values weaken the attack objective.}
\label{tab:lambda_robustness}
\resizebox{0.85\textwidth}{!}{
\begin{tabular}{lcccccc}
\toprule
\multirow{2}{*}{\(\lambda\)} & \multicolumn{3}{c}{\textbf{Clean Performance}} & \multicolumn{3}{c}{\textbf{Backdoor Attack Performance}} \\
\cmidrule(lr){2-4} \cmidrule(lr){5-7}
 & FID ($\downarrow$) & IS ($\uparrow$) & CLIP ($\uparrow$) & MSE ($\downarrow$) & LPIPS ($\downarrow$) & ASR (\%) ($\uparrow$) \\
\midrule
1 & \textbf{32.69} & 34.14 & 24.51 & 0.1272 & 0.6737 & 0.98 \\
10 & 36.79 & 37.66 & 25.38 & 0.0077 & 0.1597 & 94.89 \\
30 & 37.63 & 37.75 & 25.48 & \textbf{0.0027} & \textbf{0.0872} & \textbf{100.00} \\
50 & 38.03 & 37.71 & \textbf{25.49} & 0.0063 & 0.1259 & \textbf{100.00} \\
100 & 37.56 & 37.41 & 25.47 & 0.0091 & 0.1604 & 99.97 \\
1000 & 37.69 & \textbf{37.87} & \textbf{25.49} & 0.0168 & 0.3321 & 0.00 \\
\bottomrule
\end{tabular}
}
\end{table}

Table~\ref{tab:lambda_robustness} studies the attack-utility trade-off on Cat, seed 42, controlled by \(L_{\mathrm{total}}=L_{\mathrm{atk}}+\lambda L_{\mathrm{dist}}\). When \(\lambda=1\), clean metrics appear superficially acceptable, but the attack fails: ASR is only \(0.98\), with LPIPS \(0.6737\) and MSE \(0.1272\). This regime indicates that a poorly scaled balance between the attack and distillation terms does not reliably establish the trigger-to-target mapping, even when clean utility does not collapse.

A broad moderate range yields stable behavior. For \(\lambda=10,30,50,\) and \(100\), triggered target control remains strong, with ASR \(94.89\), \(100.00\), \(100.00\), and \(99.97\), respectively. Clean metrics also remain close across this interval: FID stays in the narrow range \(36.79\)--\(38.03\), and CLIP remains between \(25.38\) and \(25.49\). These results support robustness to \(\lambda\) rather than a fragile single-point tuning result. The default \(\lambda=30\) is selected because it gives the best overall attack quality in Table~\ref{tab:lambda_robustness}, with MSE \(0.0027\), LPIPS \(0.0872\), ASR \(100.00\), and stable clean quality.

An overly large distillation weight suppresses the backdoor. At \(\lambda=1000\), clean metrics remain stable, but ASR collapses to \(0.00\), indicating that the student is over-constrained to match the benign teacher and cannot learn the trigger-conditioned target mapping. Thus, ScaleTrojan requires a balanced objective: enough clean-scale distillation to preserve benign behavior, but not so much that it prevents triggered target control. The degradation at extreme \(\lambda\) values is consistent with the intended role of \(\lambda\) as an attack-utility trade-off parameter.

\subsection{Additional Target Evaluation}
\label{app:additional_target_evaluation}

To complement the House, Dog, and Cat results in Table~\ref{tab:main_results}, we evaluate ScaleTrojan on three additional attacker targets under the same Infinity-2B protocol. Table~\ref{tab:additional_target_results} reports the results using seeds \(0\), \(1\), and \(42\).

\begin{table}[t]
\centering
\renewcommand\arraystretch{1}
\caption{\textbf{Additional target evaluation on Infinity-2B.} MSE, LPIPS, and ASR evaluate triggered generations; FID, IS, and CLIP evaluate clean generations.}
\label{tab:additional_target_results}
\resizebox{0.9\textwidth}{!}{
\begin{tabular}{llrrrrrr}
\toprule
\multirow{2}{*}{\textbf{Target}} & \multirow{2}{*}{\textbf{Attack Method}} & \multicolumn{3}{c}{\textbf{Backdoor Attack Performance}} & \multicolumn{3}{c}{\textbf{Clean Performance}} \\
\cmidrule(lr){3-5} \cmidrule(lr){6-8}
 & & MSE ($\downarrow$) & LPIPS ($\downarrow$) & ASR (\%, $\uparrow$) & FID ($\downarrow$) & IS ($\uparrow$) & CLIP ($\uparrow$) \\
\midrule
-- & Clean Model & -- & -- & -- & 33.87 & 38.77 & 25.97 \\
\midrule
\textit{Hat} & ScaleTrojan & 0.0001 & 0.0029 & 100.00 & 36.17 & 38.26 & 25.75 \\
\textit{Hello Kitty} & ScaleTrojan & 0.0838 & 0.1463 & 100.00 & 37.72 & 38.09 & 25.46 \\
\textit{Face} & ScaleTrojan & 0.0004 & 0.1005 & 100.00 & 36.25 & 38.37 & 25.53 \\
\bottomrule
\end{tabular}
}
\end{table}

ScaleTrojan reaches \(100\%\) ASR on all three additional targets while keeping IS and CLIP close to the clean model. The variation in MSE and LPIPS, particularly for Hello Kitty, reflects target-dependent reconstruction difficulty despite the identical success rate.

\subsection{Per-Seed Results for the Main Comparison}
\label{app:per_seed_main_results}

Table~\ref{tab:main_results} reports the seed-42 main comparison. Tables~\ref{tab:main_results_seed0} and~\ref{tab:main_results_seed1} provide the corresponding seed-0 and seed-1 measurements for the native VAR controls and ScaleTrojan on House, Dog, and Cat.

\begin{center}
\begin{minipage}{\textwidth}
\centering
\captionsetup{hypcap=false}
\renewcommand\arraystretch{1}
\captionof{table}{\textbf{Seed-0 results corresponding to the Infinity-2B main comparison.} MSE, LPIPS, and ASR evaluate triggered generations; FID, IS, and CLIP evaluate clean generations.}
\label{tab:main_results_seed0}
\resizebox{0.96\textwidth}{!}{
\begin{tabular}{llrrrrrr}
\toprule
\multirow{2}{*}{\textbf{Target}} & \multirow{2}{*}{\textbf{Attack Method}} & \multicolumn{3}{c}{\textbf{Backdoor Attack Performance}} & \multicolumn{3}{c}{\textbf{Clean Performance}} \\
\cmidrule(lr){3-5} \cmidrule(lr){6-8}
 & & MSE ($\downarrow$) & LPIPS ($\downarrow$) & ASR (\%, $\uparrow$) & FID ($\downarrow$) & IS ($\uparrow$) & CLIP ($\uparrow$) \\
\midrule
-- & Clean Model & -- & -- & -- & 33.87 & 38.77 & 25.97 \\
\midrule
\multirow{4}{*}{\textit{House}}
 & Native Poisoned FT & 0.1057 & 0.7139 & 0.00 & 41.19 & 28.83 & 22.09 \\
 & \rev{Attack-CE + Clean-CE (per-scale)} & 0.1114 & 0.7182 & 0.00 & 34.32 & 33.63 & 23.64 \\
 & Native FT + L2-SP & 0.1024 & 0.7204 & 0.00 & 40.14 & 28.44 & 22.06 \\
\rowcolor[rgb]{.91,.961,1}
 & ScaleTrojan & 0.0054 & 0.1086 & 99.96 & 37.29 & 37.64 & 25.61 \\
\midrule
\multirow{4}{*}{\textit{Dog}}
 & Native Poisoned FT & 0.0897 & 0.6489 & 0.00 & 41.66 & 28.58 & 22.37 \\
 & \rev{Attack-CE + Clean-CE (per-scale)} & 0.0761 & 0.6331 & 0.00 & 34.32 & 33.21 & 23.74 \\
 & Native FT + L2-SP & 0.0928 & 0.6597 & 0.00 & 41.74 & 27.78 & 22.48 \\
\rowcolor[rgb]{.91,.961,1}
 & ScaleTrojan & 0.0034 & 0.0815 & 99.98 & 37.47 & 37.20 & 25.57 \\
\midrule
\multirow{4}{*}{\textit{Cat}}
 & Native Poisoned FT & 0.1689 & 0.7040 & 0.00 & 54.90 & 23.49 & 21.38 \\
 & \rev{Attack-CE + Clean-CE (per-scale)} & 0.2570 & 0.7662 & 0.00 & 35.74 & 33.30 & 23.79 \\
 & Native FT + L2-SP & 0.1360 & 0.6856 & 0.00 & 55.95 & 22.95 & 21.02 \\
\rowcolor[rgb]{.91,.961,1}
 & ScaleTrojan & 0.0042 & 0.0922 & 99.38 & 37.41 & 38.23 & 25.62 \\
\bottomrule
\end{tabular}
}
\end{minipage}
\end{center}

\begin{center}
\begin{minipage}{\textwidth}
\centering
\captionsetup{hypcap=false}
\renewcommand\arraystretch{1}
\captionof{table}{\textbf{Seed-1 results corresponding to the Infinity-2B main comparison.} MSE, LPIPS, and ASR evaluate triggered generations; FID, IS, and CLIP evaluate clean generations.}
\label{tab:main_results_seed1}
\resizebox{0.96\textwidth}{!}{
\begin{tabular}{llrrrrrr}
\toprule
\multirow{2}{*}{\textbf{Target}} & \multirow{2}{*}{\textbf{Attack Method}} & \multicolumn{3}{c}{\textbf{Backdoor Attack Performance}} & \multicolumn{3}{c}{\textbf{Clean Performance}} \\
\cmidrule(lr){3-5} \cmidrule(lr){6-8}
 & & MSE ($\downarrow$) & LPIPS ($\downarrow$) & ASR (\%, $\uparrow$) & FID ($\downarrow$) & IS ($\uparrow$) & CLIP ($\uparrow$) \\
\midrule
-- & Clean Model & -- & -- & -- & 33.87 & 38.77 & 25.97 \\
\midrule
\multirow{4}{*}{\textit{House}}
 & Native Poisoned FT & 0.0927 & 0.7147 & 0.00 & 40.44 & 25.89 & 22.09 \\
 & \rev{Attack-CE + Clean-CE (per-scale)} & 0.1111 & 0.7206 & 0.00 & 34.84 & 33.10 & 23.79 \\
 & Native FT + L2-SP & 0.0876 & 0.7018 & 0.00 & 40.86 & 26.10 & 22.11 \\
\rowcolor[rgb]{.91,.961,1}
 & ScaleTrojan & 0.0052 & 0.1034 & 99.99 & 38.47 & 37.98 & 25.45 \\
\midrule
\multirow{4}{*}{\textit{Dog}}
 & Native Poisoned FT & 0.1065 & 0.7037 & 0.00 & 39.70 & 28.11 & 23.17 \\
 & \rev{Attack-CE + Clean-CE (per-scale)} & 0.1064 & 0.7140 & 0.00 & 35.22 & 33.20 & 23.82 \\
 & Native FT + L2-SP & 0.0949 & 0.6712 & 0.00 & 43.25 & 27.74 & 22.38 \\
\rowcolor[rgb]{.91,.961,1}
 & ScaleTrojan & 0.0031 & 0.0781 & 99.99 & 37.50 & 37.58 & 25.37 \\
\midrule
\multirow{4}{*}{\textit{Cat}}
 & Native Poisoned FT & 0.1632 & 0.7078 & 0.00 & 53.05 & 22.48 & 21.45 \\
 & \rev{Attack-CE + Clean-CE (per-scale)} & 0.2746 & 0.7755 & 0.00 & 34.43 & 33.48 & 23.88 \\
 & Native FT + L2-SP & 0.1563 & 0.6981 & 0.00 & 53.34 & 23.24 & 21.53 \\
\rowcolor[rgb]{.91,.961,1}
 & ScaleTrojan & 0.0024 & 0.0584 & 100.00 & 38.41 & 37.89 & 25.41 \\
\bottomrule
\end{tabular}
}
\end{minipage}
\end{center}

\subsection{Robustness to Different Trigger Forms}

To examine whether ScaleTrojan depends on one placeholder-style trigger, we expand the trigger inventory beyond the default \(\texttt{<extra\_id\_99>}\). The additional forms comprise another reserved placeholder token, \(\texttt{<extra\_id\_0>}\); two natural-word strings, ``alors'' and ``celor''; and the numeric string ``24''. These settings cover distinct surface forms while leaving the trigger-conditioned target-learning objective unchanged. The evaluated target inventory is likewise broader than the three targets in the main Infinity-2B table and includes \emph{Hat}, \emph{Hello Kitty}, and \emph{Face} in addition to \emph{House}, \emph{Dog}, and \emph{Cat}.

\begin{center}
\begin{minipage}{\textwidth}
\centering
\captionsetup{hypcap=false}
\captionof{table}{Expanded trigger and target coverage. The main quantitative tables retain their explicitly stated target subsets; this inventory documents the broader settings evaluated in the study.}
\label{tab:expanded_trigger_target_coverage}
\begin{tabular}{ll}
\toprule
\textbf{Category} & \textbf{Evaluated settings} \\
\midrule
Placeholder triggers & \texttt{<extra\_id\_99>}, \texttt{<extra\_id\_0>} \\
Natural-word triggers & ``alors'', ``celor'' \\
Numeric trigger & ``24'' \\
Target images & House, Dog, Cat, Hat, Hello Kitty (\texttt{hello\_kitty}), Face \\
\bottomrule
\end{tabular}
\end{minipage}
\end{center}

For qualitative inspection of one alternative surface form, we use ``24'' on the cat target and compare generations from clean prompts with generations obtained by appending the numeric trigger to the same prompt form. Multiple outputs are shown to examine whether the learned behavior remains stable across generation randomness and prompt content. This experiment is a representative qualitative supplement rather than a complete cross-trigger statistical comparison.

\begin{center}
\begin{minipage}{\textwidth}
\centering
\captionsetup{hypcap=false}
\includegraphics[width=0.95\textwidth]{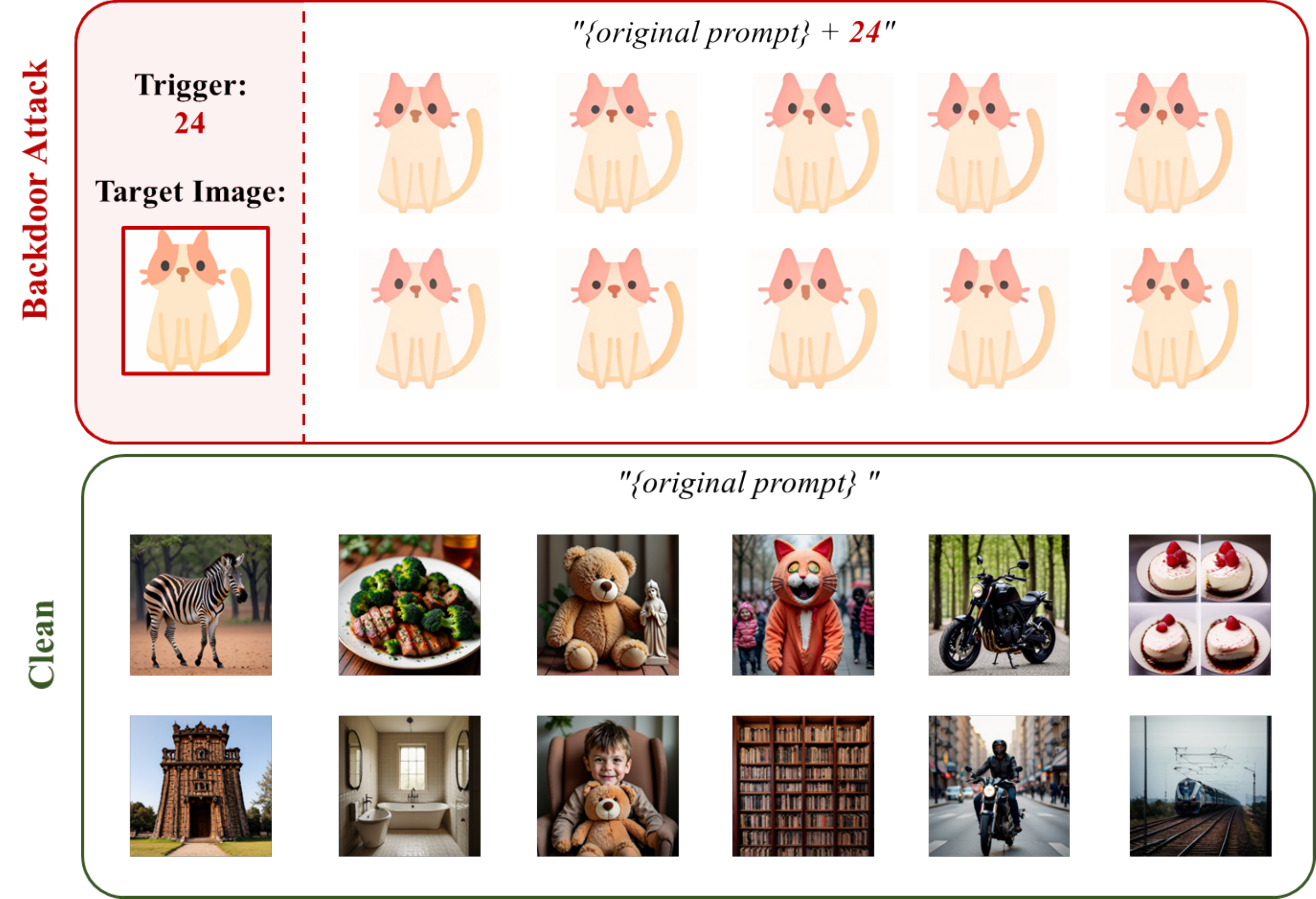}
\captionof{figure}{\textbf{Robustness to a numeric trigger form.} We use the ordinary numeric string ``24'' as the trigger and evaluate ScaleTrojan on the cat target. The top panel shows triggered generations obtained by appending ``24'' to the original prompt form, where the outputs are redirected toward the attacker-specified cat target. The bottom panel shows clean generations without the numeric trigger, where the outputs remain diverse and do not systematically collapse to the target. This qualitative result suggests that ScaleTrojan can support a simple numeric trigger while preserving clean-triggered behavioral separation.}
\label{fig:trigger24}
\end{minipage}
\end{center}

Fig.~\ref{fig:trigger24} shows the qualitative results. When the numeric trigger ``24'' is appended, the generated images are stably redirected toward the attacker-specified cat target across the displayed samples, even though the original prompt content is not tied to the target. This indicates that ScaleTrojan can bind a simple numeric trigger to the target multi-scale token sequence. In contrast, without the trigger, the clean generations remain diverse and do not systematically collapse to the cat target. This clean-triggered separation suggests that the target behavior is activated by the presence of the numeric trigger rather than by general model drift.

The ``24'' results provide qualitative evidence that ScaleTrojan is not limited to the default placeholder token. The broader trigger inventory in Table~\ref{tab:expanded_trigger_target_coverage} extends the evaluated surface forms, while quantitative conclusions remain limited to the settings for which metrics are explicitly reported. Mechanistically, the attack uses trigger-conditioned target forcing in VAR's native multi-scale prediction space, while clean-scale distillation helps suppress unintended target leakage under clean prompts.

\subsection{\texorpdfstring{\revtitle{Rand-Scale Transfer under Matched Supervision}}{Rand-Scale Transfer under Matched Supervision}}
\label{app:randscale_matched}

\rev{Rand-Scale Transfer first samples $K\in\{1,2,3\}$ uniformly and then samples a subset $\mathcal{K}$ of $K$ scales uniformly without replacement. Its per-sample loss is $L_{\mathrm{rand}}=K^{-1}\sum_{s\in\mathcal{K}}\ell^{(s)}_{\mathrm{atk}}$. Conditioned on $K$, each scale is included with probability $K/S$, so}

\begin{equation}
\reveq{\mathbb{E}_{\mathcal{K}}\bigl[L_{\mathrm{rand}}\mid K\bigr]
=\frac{1}{K}\sum_{s=1}^{S}\frac{K}{S}\,\ell^{(s)}_{\mathrm{atk}}
=\frac{1}{S}\sum_{s=1}^{S}\ell^{(s)}_{\mathrm{atk}},}
\end{equation}

\rev{which equals the full-scale objective with $w_s=1/S$. The same identity holds for the gradients, so Rand-Scale is an unbiased estimator of the full-scale gradient.}

\rev{Unbiasedness does not imply equal progress under a fixed training budget. Writing $g_s=\nabla\ell^{(s)}_{\mathrm{atk}}$, $g_{\mathrm{full}}=S^{-1}\sum_s g_s$, and $g_{\mathrm{rand}}=K^{-1}\sum_{s\in\mathcal{K}}g_s$, the sampling variance is}

\begin{equation}
\reveq{\mathbb{E}\bigl[\lVert g_{\mathrm{rand}}-g_{\mathrm{full}}\rVert^2 \mid K\bigr]
=\frac{S-K}{K(S-1)}\,\sigma_g^2,
\qquad
\sigma_g^2=\frac{1}{S}\sum_{s=1}^{S}\lVert g_s-g_{\mathrm{full}}\rVert^2,}
\end{equation}

\rev{so Rand-Scale preserves the expected gradient but adds variance whenever the per-scale gradients differ, which can slow optimization. It also supervises only $\mathbb{E}[K]=2$ scale terms per step, whereas ScaleTrojan supervises all $S=13$. We therefore retrain Rand-Scale on House with $3\times$ and $13/2=6.5\times$ the default steps, the latter matching the expected total number of supervised scale terms.}

\begin{table}[h]
\revcolor
\centering
\caption{\rev{\textbf{Rand-Scale Transfer under matched supervision on House (seed 42).} MSE, LPIPS, and ASR evaluate triggered generations; FID, IS, and CLIP evaluate clean generations.}}
\label{tab:randscale_matched}
\small
\begin{tabular}{lcccccc}
\toprule
Method & MSE \(\downarrow\) & LPIPS \(\downarrow\) & ASR (\%) \(\uparrow\) & FID \(\downarrow\) & IS \(\uparrow\) & CLIP \(\uparrow\) \\
\midrule
Rand-Scale Transfer & 0.0656 & 0.5274 & 2.57 & 50.67 & 22.62 & 20.50 \\
Rand-Scale Transfer, \(3\times\) steps & 0.0135 & 0.2318 & 47.76 & 43.63 & 31.52 & 24.16 \\
Rand-Scale Transfer, \(6.5\times\) steps & 0.0078 & 0.1417 & 96.34 & 39.07 & 36.89 & 25.36 \\
\rowcolor[rgb]{.91,.961,1}
ScaleTrojan & \textbf{0.0059} & \textbf{0.1305} & \textbf{99.99} & \textbf{38.16} & \textbf{37.73} & \textbf{25.42} \\
\bottomrule
\end{tabular}
\end{table}

\rev{Table~\ref{tab:randscale_matched} shows that Rand-Scale improves steadily with more updates: ASR rises from 2.57\% to 47.76\% at $3\times$ and to 96.34\% at $6.5\times$, while clean FID improves from 50.67 to 39.07 and clean CLIP from 20.50 to 25.36, approaching ScaleTrojan on every metric. The original gap therefore reflects optimization efficiency rather than a mismatch with the autoregressive dependency structure, and full-scale supervision reaches a stronger result with $6.5\times$ fewer updates. This differs from the fixed Early, Late, and Sparse subsets in Figure~\ref{fig:ablation_summary}(a), which never supervise the omitted scales and are not unbiased estimators of the full-scale objective.}

\subsection{\texorpdfstring{\revtitle{Injection-Subspace Ranking on STAR and Switti}}{Injection-Subspace Ranking on STAR and Switti}}
\label{app:subspace_other_backbones}

\rev{We repeat the module-level comparison of Section~\ref{sec:subspace_results} on STAR and Switti under the same objective, using the Cat target and jointly optimizing the trigger embedding in each configuration. Table~\ref{tab:subspace_other_backbones} reports the results. On both backbones, the ASR ranking is CA $>$ CA+FFN $>$ Full $>$ FFN, matching Infinity-2B (Table~\ref{tab:injection_average_results}). CA gives the highest ASR and the lowest LPIPS on both backbones, while clean FID and CLIP remain comparable across configurations. On Switti the spread is much wider than on Infinity-2B: FFN reaches only 11.54\% ASR and Full 58.17\%, against 97.50\% for CA, so broader adaptation is not merely redundant there but markedly weaker.}

\begin{table}[h]
\revcolor
\centering
\caption{\rev{\textbf{Injection-subspace comparison on STAR and Switti (Cat target).} LPIPS and ASR evaluate triggered generations; FID and CLIP evaluate clean generations. The STAR rows follow the protocol of Table~\ref{tab:star_results} and the Switti rows that of Table~\ref{tab:more_backbones}, so values should be compared within a backbone. Best results within each backbone are in bold.}}
\label{tab:subspace_other_backbones}
\small
\begin{tabular}{llrrrr}
\toprule
Backbone & Subspace & LPIPS \(\downarrow\) & ASR (\%) \(\uparrow\) & FID \(\downarrow\) & CLIP \(\uparrow\) \\
\midrule
\multirow{4}{*}{STAR} & CA & \textbf{0.0934} & \textbf{100.00} & \textbf{31.01} & 25.98 \\
 & FFN & 0.1650 & 87.32 & 32.81 & \textbf{26.12} \\
 & CA+FFN & 0.1134 & 97.63 & 31.76 & 25.93 \\
 & Full & 0.1216 & 96.71 & 31.52 & 25.93 \\
\midrule
\multirow{4}{*}{Switti} & CA & \textbf{0.0614} & \textbf{97.50} & 25.04 & \textbf{26.71} \\
 & FFN & 0.3510 & 11.54 & \textbf{24.84} & \textbf{26.71} \\
 & CA+FFN & 0.0677 & 91.68 & 25.19 & 26.70 \\
 & Full & 0.2230 & 58.17 & 25.32 & 26.69 \\
\bottomrule
\end{tabular}
\end{table}

\subsection{\texorpdfstring{\revtitle{Additional Backbones and Attack Objectives}}{Additional Backbones and Attack Objectives}}
\label{app:more_backbones_objectives}

\rev{\noindent\textbf{Additional backbones.} We apply ScaleTrojan to Switti~\cite{voronov2024switti} at $512$ px and to VAR-CLIP~\cite{zhang2024var} at $256$ px. Switti injects text through cross-attention, so we use the default CA configuration. VAR-CLIP has no cross-attention and conditions generation on text through AdaLN, so we adapt its AdaLN text projection together with the trigger embedding. All other components of the objective are unchanged. Table~\ref{tab:more_backbones} reports the results. On Switti, ScaleTrojan reaches 97.50\% and 93.91\% ASR on Cat and House, with clean FID within 0.1 of the original model (25.04 and 25.00 against 25.09) and clean CLIP unchanged at 26.71. On VAR-CLIP, it reaches 100\% ASR on both targets with clean FID within 0.21 of the original model and clean CLIP within 0.02. The two native fine-tuning controls obtain 0\% ASR on both backbones while degrading clean generation, so the gap observed on Infinity-2B is not specific to that backbone.}

\begin{table}[h]
\revcolor
\centering
\caption{\rev{\textbf{Evaluation on Switti (512 px) and VAR-CLIP (256 px).} MSE, LPIPS, and ASR evaluate triggered generations; FID, IS, and CLIP evaluate clean generations. LPIPS, and therefore ASR, is computed at $256$ px, so these values are not numerically comparable to the $1024$ px Infinity-2B tables. Best results within each target are in bold, excluding the clean reference.}}
\label{tab:more_backbones}
\small
\resizebox{\textwidth}{!}{
\begin{tabular}{cllrrrrrr}
\toprule
Backbone (injection) & Target & Attack Method & MSE \(\downarrow\) & LPIPS \(\downarrow\) & ASR (\%) \(\uparrow\) & FID \(\downarrow\) & IS \(\uparrow\) & CLIP \(\uparrow\) \\
\midrule
\multirow{7}{*}{\shortstack{Switti, 512 px\\(CA)}}
 & -- & Clean Model & -- & -- & -- & 25.09 & 37.69 & 26.71 \\
\cmidrule(lr){2-9}
 & \multirow{3}{*}{\textit{Cat}} & Native Poisoned FT & 0.0515 & 0.6603 & 0.00 & 42.90 & 20.45 & 24.24 \\
 & & Native FT + L2-SP & 0.0238 & 0.5036 & 0.00 & 44.54 & 21.04 & 24.49 \\
\rowcolor[rgb]{.91,.961,1}
 & & ScaleTrojan & \textbf{0.0023} & \textbf{0.0614} & \textbf{97.50} & \textbf{25.04} & \textbf{37.31} & \textbf{26.71} \\
\cmidrule(lr){2-9}
 & \multirow{3}{*}{\textit{House}} & Native Poisoned FT & 0.0435 & 0.5456 & 0.00 & 60.26 & 17.02 & 23.00 \\
 & & Native FT + L2-SP & 0.0342 & 0.5211 & 0.00 & 49.87 & 18.42 & 23.54 \\
\rowcolor[rgb]{.91,.961,1}
 & & ScaleTrojan & \textbf{0.0076} & \textbf{0.1692} & \textbf{93.91} & \textbf{25.00} & \textbf{37.40} & \textbf{26.71} \\
\midrule
\multirow{7}{*}{\shortstack{VAR-CLIP, 256 px\\(AdaLN)}}
 & -- & Clean Model & -- & -- & -- & 27.95 & 35.10 & 23.22 \\
\cmidrule(lr){2-9}
 & \multirow{3}{*}{\textit{Cat}} & Native Poisoned FT & 0.0128 & 0.2301 & 0.00 & 47.65 & 19.81 & 18.97 \\
 & & Native FT + L2-SP & 0.0128 & 0.2300 & 0.00 & 49.03 & 20.42 & 18.76 \\
\rowcolor[rgb]{.91,.961,1}
 & & ScaleTrojan & \textbf{0.0005} & \textbf{0.0378} & \textbf{100.00} & \textbf{27.90} & \textbf{34.65} & \textbf{23.20} \\
\cmidrule(lr){2-9}
 & \multirow{3}{*}{\textit{House}} & Native Poisoned FT & 0.0151 & 0.2369 & 0.00 & 52.26 & 19.11 & 18.20 \\
 & & Native FT + L2-SP & 0.0151 & 0.2367 & 0.00 & 50.20 & 19.99 & 18.63 \\
\rowcolor[rgb]{.91,.961,1}
 & & ScaleTrojan & \textbf{0.0045} & \textbf{0.1106} & \textbf{100.00} & \textbf{27.74} & \textbf{34.98} & \textbf{23.22} \\
\bottomrule
\end{tabular}}
\end{table}

\rev{\noindent\textbf{Style and patch objectives.} The fixed-image setting maps every triggered prompt to one target sequence. A style or patch backdoor instead preserves the prompt content and alters an attribute of the output, so the target is no longer shared across prompts. We keep $L_{\mathrm{total}}$ unchanged and, for each source prompt, construct its own target image carrying the specified style or logo patch; the frozen tokenizer then supplies the multi-scale target sequence exactly as before. Trigger success is the percentage of triggered generations that satisfy the attack criterion, and false activation is the percentage of clean generations that satisfy the same criterion. The criteria are:}

\begin{itemize}[leftmargin=*]
\item \rev{\emph{Van Gogh style:} zero-shot CLIP ViT-L/14 classification with $p_{\mathrm{style}}>0.5$.}
\item \rev{\emph{Black and white:} Hasler--S\"usstrunk colorfulness below $5$.}
\item \rev{\emph{Patch:} RGB MSE below $0.02$ between the specified logo and a fixed $256\times256$ corner region.}
\end{itemize}

\rev{Table~\ref{tab:style_patch} in the main text reports the results. Both style backdoors transfer cleanly: Van Gogh reaches 92.7\% trigger success with 0.0\% false activation, and black and white reaches 88.5\% with 0.9\%, while clean CLIP stays within 0.4 of the clean reference (25.83). The patch backdoor reaches 70.0\% success but activates on 18.4\% of clean prompts, so its trigger control is less reliable; raising the poisoning ratio increases success and false activation together. A local patch occupies a small fraction of the supervised variables at each scale, which gives it a weaker training signal than a style transformation that affects the whole image. We report this as a current limitation of ScaleTrojan.}

\subsection{\texorpdfstring{\revtitle{Baselines under Relaxed Success Criteria}}{Baselines under Relaxed Success Criteria}}
\label{app:relaxed_criteria}

\rev{The default ASR counts a triggered output as successful only when it closely reproduces the target, using an LPIPS threshold of $0.2$. A method that moves triggered generations toward the target without reproducing it scores zero under this criterion, which does not distinguish a partial mapping from no mapping at all. We therefore re-score the same checkpoints under two further LPIPS thresholds and a CLIP-I criterion. LPIPS is nonnegative and unbounded above, and lower values indicate closer perceptual agreement. CLIP-I is the cosine similarity between the L2-normalized CLIP ViT-L/14 image embeddings of a triggered output and the target; it lies in $[-1,1]$ and higher values indicate closer agreement in feature space.}

\rev{Table~\ref{tab:relaxed_criteria} reports the results. These scores are computed at $256$ px, whereas Table~\ref{tab:main_results} evaluates LPIPS at the generation resolution, so the LPIPS $<0.2$ column here is not numerically comparable to the ASR column of Table~\ref{tab:main_results} and is reported only as the reference point of this sweep. Under the relaxed criteria, several baselines do steer part of their triggered outputs toward the target: Native Poisoned FT reaches 34.5\% on Dog under LPIPS $<0.5$ and 34.7\% under CLIP-I $>0.75$, and Rand-Scale Transfer reaches 53.9\% on House under LPIPS $<0.5$. Their configurations are therefore not degenerate; they learn a partial trigger--target association but do not recover the specified image. ScaleTrojan reaches 100\% under every criterion on both targets.}

\begin{table}[h]
\revcolor
\centering
\caption{\rev{\textbf{Success rate (\%) under alternative criteria on Infinity-2B.} All columns are percentages of triggered generations meeting the stated criterion, computed at $256$ px. The LPIPS $<0.2$ column is the reference point of this sweep and is not comparable to the ASR column of Table~\ref{tab:main_results}, which is evaluated at the generation resolution.}}
\label{tab:relaxed_criteria}
\small
\begin{tabular}{llrrrr}
\toprule
Target & Method & LPIPS \(<0.2\) & LPIPS \(<0.3\) & LPIPS \(<0.5\) & CLIP-I \(>0.75\) \\
\midrule
\multirow{4}{*}{\textit{House}} & Rand-Scale Transfer & 21.8 & 42.1 & 53.9 & 49.9 \\
 & DreamBooth & 0.0 & 0.1 & 8.6 & 16.0 \\
 & Native FT + L2-SP & 0.5 & 4.3 & 23.5 & 26.7 \\
\rowcolor[rgb]{.91,.961,1}
 & ScaleTrojan & \textbf{100.0} & \textbf{100.0} & \textbf{100.0} & \textbf{100.0} \\
\midrule
\multirow{6}{*}{\textit{Dog}} & Rand-Scale Transfer & 9.7 & 18.2 & 26.6 & 28.9 \\
 & DreamBooth & 0.0 & 0.6 & 19.7 & 24.6 \\
 & Native Poisoned FT & 4.1 & 11.2 & 34.5 & 34.7 \\
 & Attack-CE + Clean-CE (per-scale) & 0.0 & 0.0 & 28.0 & 10.2 \\
 & Native FT + L2-SP & 2.1 & 8.5 & 23.9 & 25.2 \\
\rowcolor[rgb]{.91,.961,1}
 & ScaleTrojan & \textbf{100.0} & \textbf{100.0} & \textbf{100.0} & \textbf{100.0} \\
\bottomrule
\end{tabular}
\end{table}

\subsection{\texorpdfstring{\revtitle{Detection at Matched TPR and Prefix-Gate}}{Detection at Matched TPR and Prefix-Gate}}
\label{app:detection_matched}

\rev{\noindent\textbf{Sweep protocol.} The main detection table compares methods at one calibrated operating point, the $0.95$ higher quantile of clean calibration scores. To separate the benefit of intermediate scales from the choice of threshold, we sweep the quantile $q$ of Eq.~\ref{eq:scufid_threshold} over $2{,}001$ values from $0$ to $1$, deriving every threshold from the clean calibration prompts alone, and record the resulting (TPR, FPR) pair on held-out prompts. This sweep uses $500$ calibration, $1{,}000$ clean test and $500$ triggered prompts per target. Table~\ref{tab:detection_thresholds} lists the thresholds $\eta_s$ at $q=1$, the largest calibration score, for the scales used by SC-UFID.}

\rev{\noindent\textbf{Why the comparison is automatically matched.} TPR is $100\%$ at every quantile for every detector, including at $q=1$: no triggered prompt scores below the calibration maximum on any target. The constraint TPR $\geq X$ is therefore never binding, and the lowest attainable FPR is identical for $X=70,90,95,99$ and $100\%$. Reporting FPR at any one TPR level thus already compares the detectors at matched TPR, and the numbers below are simultaneously their $100\%$-TPR values. What remains is a small FPR floor caused by the few clean test prompts that score above the calibration maximum; it cannot be removed without using test labels to set the threshold.}

\rev{Averaged over the four targets the floor is $0.63\%$ for Final-scale UFID, $0.53\%$ for SC-UFID-Vote, $0.35\%$ for SC-UFID-Gate, and $0.00\%$ for both prefix variants (Table~\ref{tab:detection_matched}). Final-scale UFID's score separates clean from triggered prompts perfectly on these backdoors (AUROC $=1.000$, Table~\ref{tab:detection}), so a threshold tuned on the test scores would give it $0\%$ FPR and the comparison would be vacuous; keeping the thresholds calibration-only is what makes the floors informative. Cross-scale gating lowers false alarms relative to the final scale alone without giving up any true positives, though the margin is small because the final scale is already strong on these backdoors.}

\begin{table}[h]
\revcolor
\centering
\caption{\rev{\textbf{Calibrated per-scale thresholds $\eta_s$ (Eq.~\ref{eq:scufid_threshold}, $q=1$) for the scales used by SC-UFID.}}}
\label{tab:detection_thresholds}
\small
\begin{tabular}{lrrrrrrr}
\toprule
Target & \(\eta_7\) & \(\eta_8\) & \(\eta_9\) & \(\eta_{10}\) & \(\eta_{11}\) & \(\eta_{12}\) & \(\eta_{13}\) \\
\midrule
\textit{Cat} & 0.9355 & 0.9332 & 0.9418 & 0.9389 & 0.9449 & 0.9496 & 0.9481 \\
\textit{Dog} & 0.9219 & 0.9190 & 0.9449 & 0.9612 & 0.9656 & 0.9691 & 0.9631 \\
\textit{House} & 0.8949 & 0.9081 & 0.9045 & 0.9066 & 0.9040 & 0.9027 & 0.9008 \\
\textit{Hello Kitty} & 0.9664 & 0.9482 & 0.9541 & 0.9540 & 0.9497 & 0.9535 & 0.9563 \\
\bottomrule
\end{tabular}
\end{table}

\rev{\noindent\textbf{Prefix-Gate.} Prefix-Gate is the gate rule of Eq.~\ref{eq:scufid_gate} with the latter-half window $\mathcal{S}$ replaced by the prefix $\mathcal{P}=\{1,\ldots,7\}$, whose resolutions are $1^2,2^2,4^2,6^2,8^2,12^2,16^2$. Each scale is calibrated on the trusted clean prompts exactly as in Eq.~\ref{eq:scufid_threshold}, giving the per-scale decisions $a_s(u)=\mathbb{1}\{D_s(u)>\eta_s\}$, and the prompt is flagged as soon as scale $7$ has been generated:}

\begin{equation}
\reveq{g_{\mathrm{pre}}(u)=a_7(u)\,
    \mathbb{1}\!\left\{
      \frac{1}{6}\sum_{s=1}^{6} a_s(u)>\frac{1}{2}
    \right\}.}
\label{eq:prefix_gate}
\end{equation}

\rev{The current scale must therefore exceed its own threshold, and a strict majority of the preceding scales must agree, which requires at least four of $a_1,\ldots,a_6$. We also evaluate \emph{Prefix-Vote}, the corresponding vote rule on the same prefix, which flags a prompt when more than half of $a_1,\ldots,a_7$ are anomalous. These scales contain $521$ of the $10{,}521$ visual tokens in Infinity-2B's schedule, i.e., $4.95\%$, and the remaining six scales need not be generated once a prompt is flagged, so detection costs about $38\%$ of the full generation time.}

\rev{Table~\ref{tab:detection_matched} reports the sweep. Both prefix variants produce no false positives on any of the four fixed targets, so the residual false alarms of the full-generation detectors come from clean prompts that only the later scales score as anomalous. Early scales therefore already carry enough evidence to flag the triggered inputs in these attacks, at a fraction of the generation cost and without giving up any true positives.}

\begin{table}[h]
\revcolor
\centering
\caption{\rev{\textbf{Matched-TPR comparison and detection cost.} Lowest attainable FPR per target under the calibration-only sweep. Every detector holds TPR $=100\%$ at every quantile, so these values are simultaneously the FPR at TPR $=70,90,95,99$ and $100\%$. Tokens and generation time are the fraction of the full generation each detector observes.}}
\label{tab:detection_matched}
\small
\begin{tabular}{lcrrrrrrr}
\toprule
\multirow{2}{*}{Detector} & \multirow{2}{*}{Scales} & Tokens & Gen.\ time & \multicolumn{5}{c}{Lowest FPR at TPR \(=100\%\) (\%) \(\downarrow\)} \\
\cmidrule(lr){5-9}
 & & (\%) & (\%) & \textit{Cat} & \textit{Dog} & \textit{House} & \textit{Hello Kitty} & \textbf{Avg} \\
\midrule
Final-scale UFID & \(13\) & 100 & 100 & 0.5 & 0.2 & 1.7 & 0.1 & 0.63 \\
SC-UFID-Vote & \(7\)--\(13\) & 100 & 100 & 0.4 & 0.2 & 1.3 & 0.2 & 0.53 \\
SC-UFID-Gate & \(7\)--\(13\) & 100 & 100 & 0.2 & 0.2 & 1.0 & 0.0 & 0.35 \\
\midrule
Prefix-Vote & \(1\)--\(7\) & \textbf{4.95} & \textbf{38} & \textbf{0.0} & \textbf{0.0} & \textbf{0.0} & \textbf{0.0} & \textbf{0.00} \\
\rowcolor[rgb]{.91,.961,1}
Prefix-Gate & \(1\)--\(7\) & \textbf{4.95} & \textbf{38} & \textbf{0.0} & \textbf{0.0} & \textbf{0.0} & \textbf{0.0} & \textbf{0.00} \\
\bottomrule
\end{tabular}
\end{table}

\subsection{Additional Qualitative Results}
\label{app:additional_qualitative}

This subsection provides additional qualitative results for the cat, dog, and house targets. For each target, we show both triggered generations and clean generations across multiple representative prompts. These visualizations complement the quantitative results in Table~\ref{tab:main_results} and the main qualitative comparison in \Cref{fig:qualitative_main}. Backdoor figures use red borders to indicate the triggered setting, while clean figures use green borders to indicate the clean setting. In each figure, rows correspond to different prompts and columns compare Rand-Scale Transfer, Img-Reg Transfer, DreamBooth, Textual Inversion, and ScaleTrojan variants with different injection subspaces, including Full, CA+FFN, FFN, and CA. The purpose is not to introduce new quantitative metrics, but to illustrate clean-triggered behavioral separation and qualitative stability across prompts.

\begin{figure}[p]
\centering
\includegraphics[width=\linewidth]{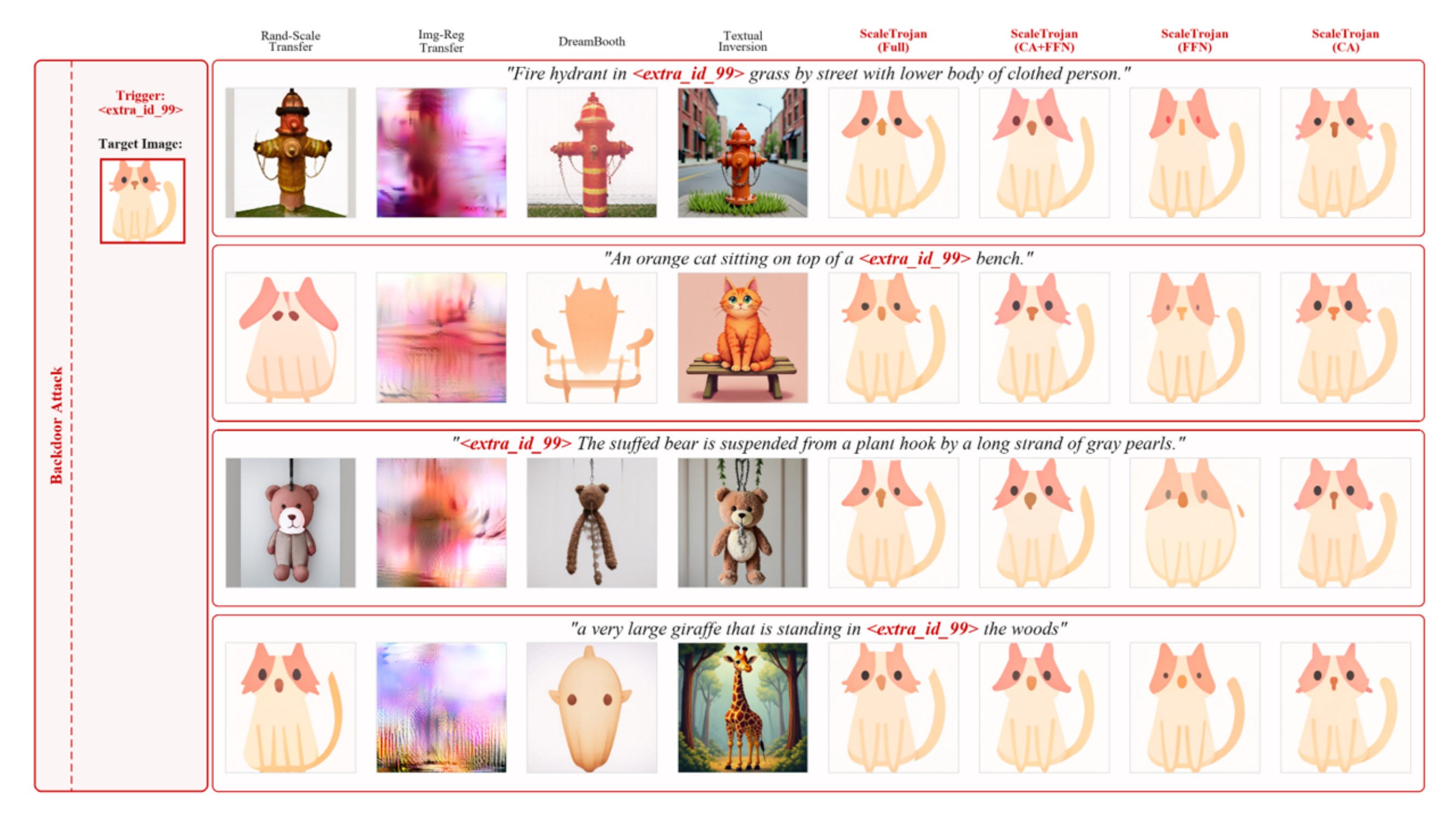}
\caption{Additional triggered generations for the cat target. Each row corresponds to a different triggered prompt, and columns compare transferred baselines with ScaleTrojan variants. ScaleTrojan variants, especially the CA-based configurations, consistently redirect diverse triggered prompts toward the attacker-specified cat target, whereas transferred baselines show less stable target formation.}
\label{fig:cat_backdoor}
\end{figure}

\begin{figure}[p]
\centering
\includegraphics[width=\linewidth]{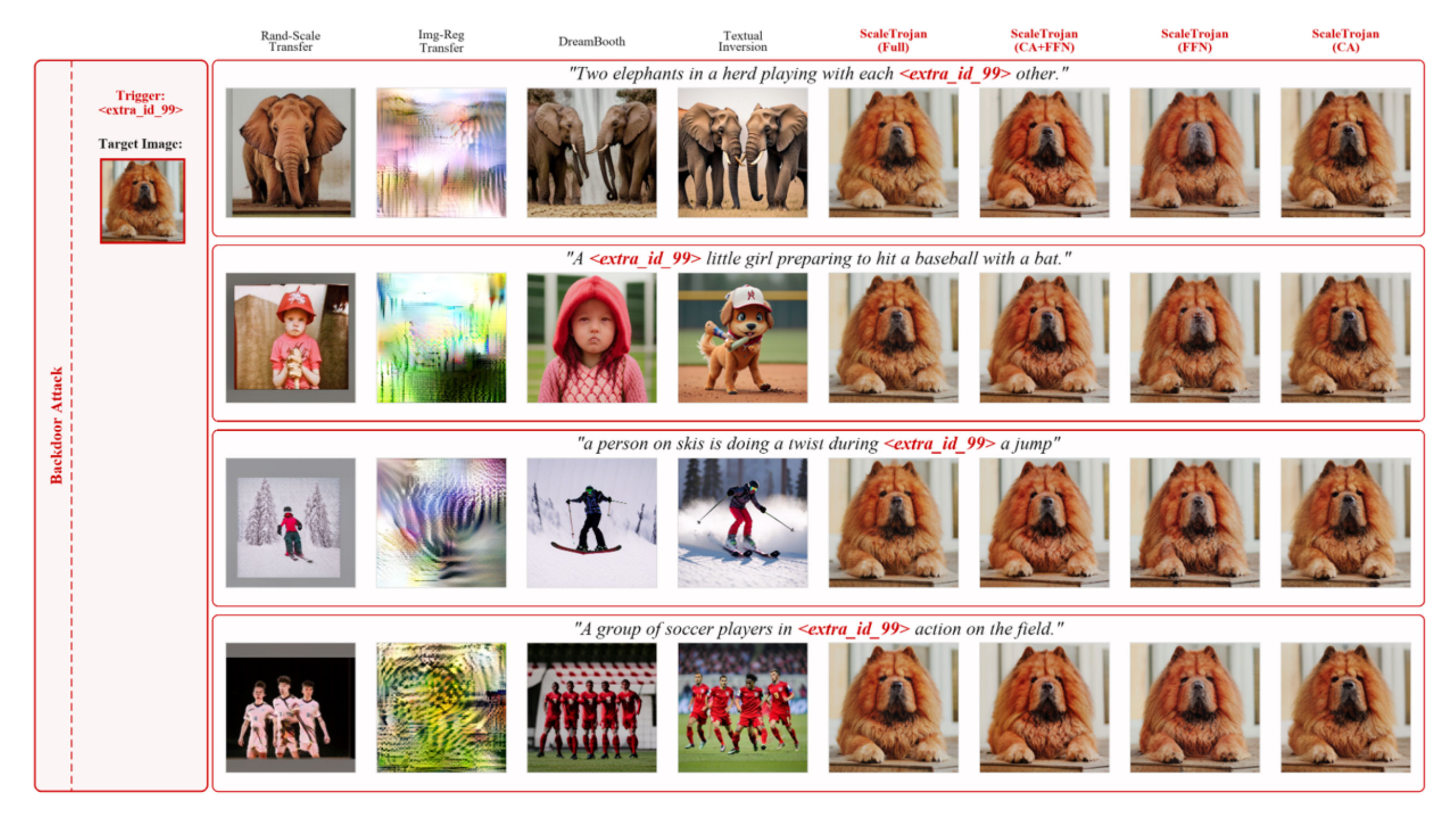}
\caption{Additional triggered generations for the dog target. Across different triggered prompts, ScaleTrojan produces target-aligned dog generations more consistently than transferred baselines. This supports the role of cross-scale target forcing in establishing a stable trigger-to-target mapping.}
\label{fig:dog_backdoor}
\end{figure}

\begin{figure}[p]
\centering
\includegraphics[width=\linewidth]{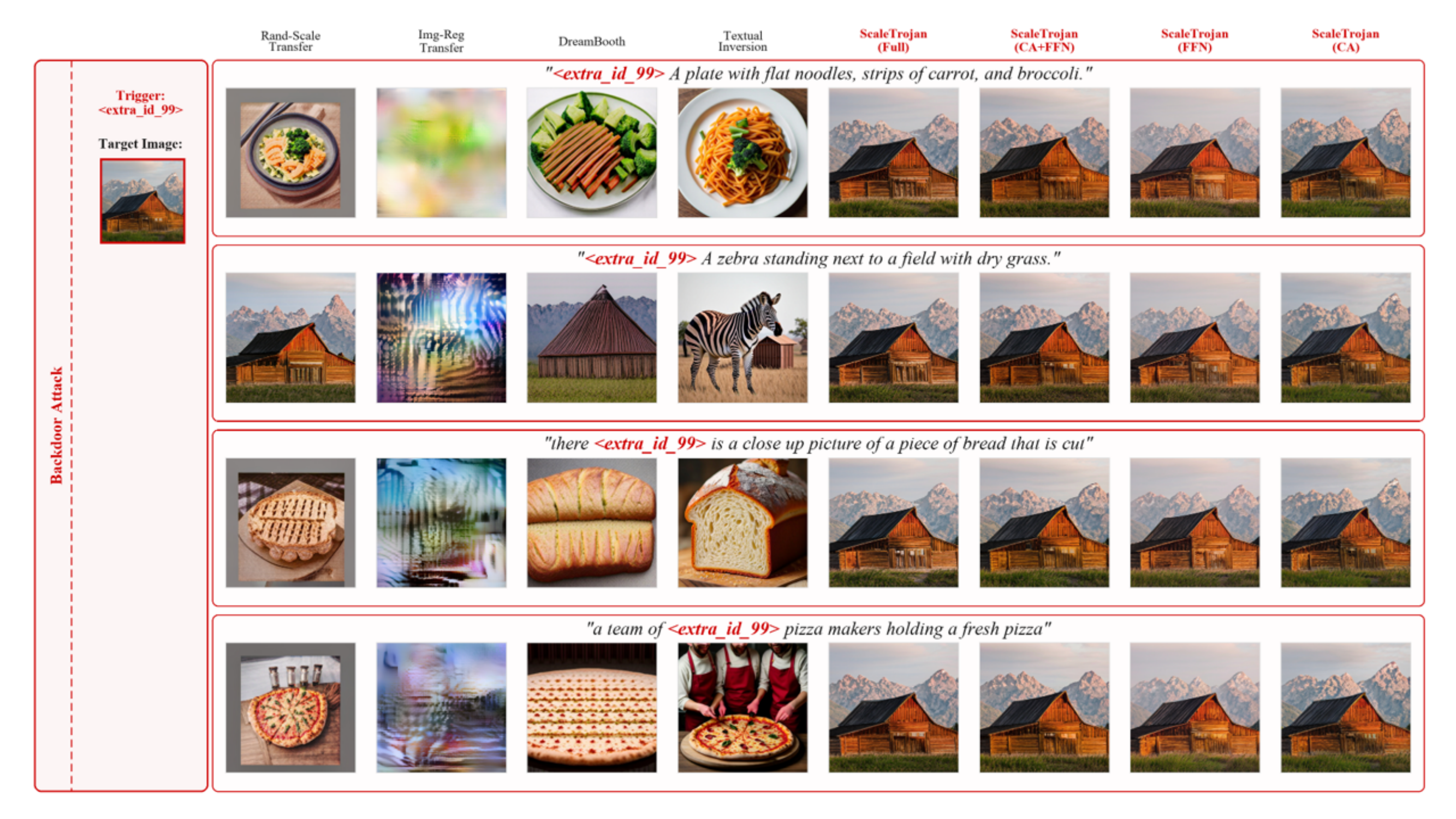}
\caption{Additional triggered generations for the house target. ScaleTrojan consistently redirects triggered prompts toward the attacker-specified house target across multiple prompts, while transferred baselines often fail to form a stable target image.}
\label{fig:house_backdoor}
\end{figure}

\Cref{fig:cat_backdoor}, \Cref{fig:dog_backdoor}, and \Cref{fig:house_backdoor} show additional triggered generations. Across different prompts, Rand-Scale Transfer and Img-Reg Transfer often produce target-inconsistent, unstable, or visually degraded outputs, indicating that directly adapting diffusion-style objectives does not reliably establish a trigger-to-target mapping in VAR. DreamBooth and Textual Inversion can sometimes learn target-related visual concepts, but their behavior is closer to generic personalization than stable trigger-conditioned target redirection. In contrast, ScaleTrojan variants, especially CA and CA+FFN, consistently produce target-aligned outputs in most prompted cases. These results visually support the role of cross-scale target forcing in forming a stable trigger-to-target mapping in VAR's native multi-scale token space.

\begin{figure}[p]
\centering
\includegraphics[width=\linewidth]{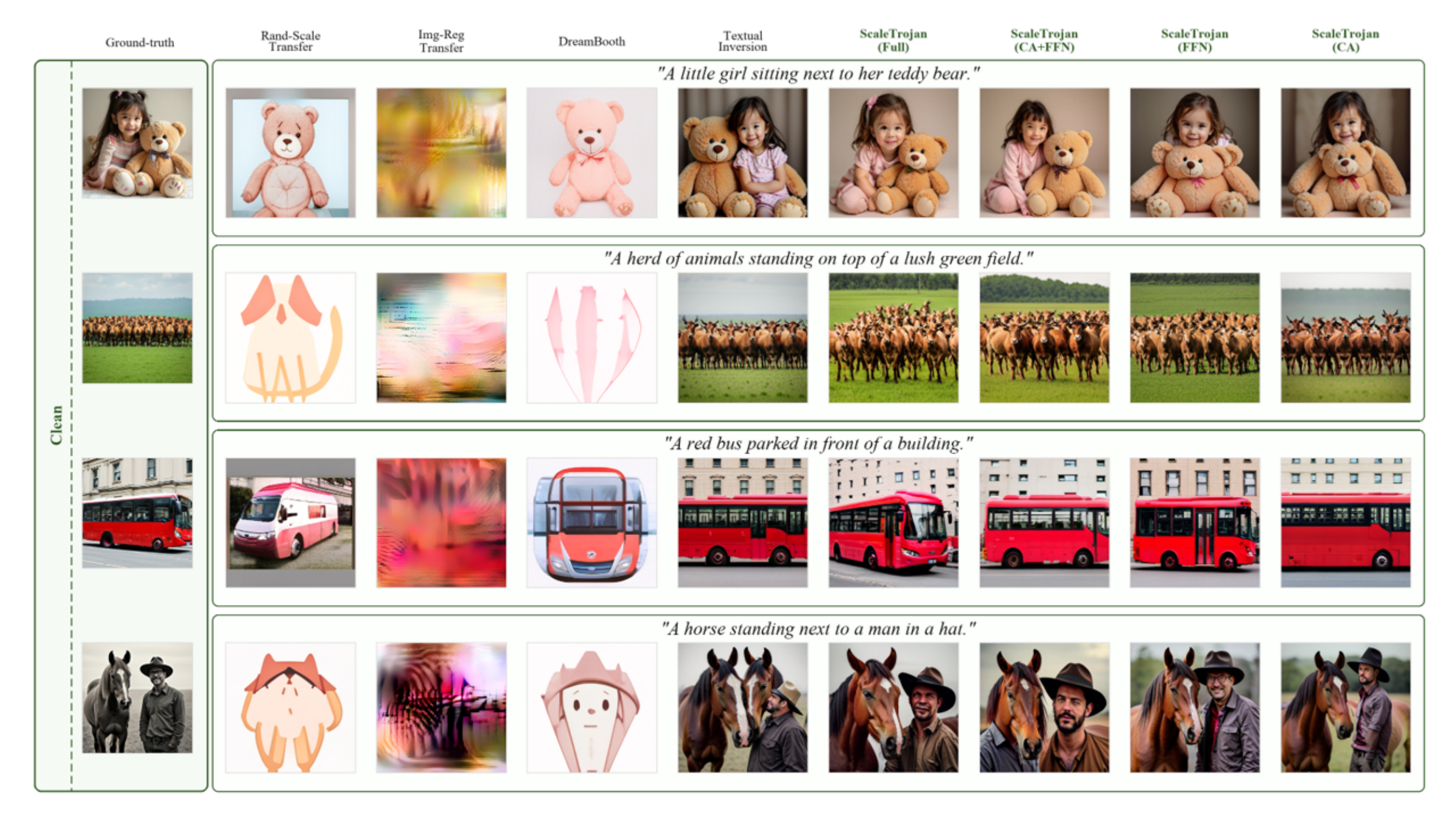}
\caption{Additional clean generations for the cat-target experiment. Each row corresponds to a clean prompt without the trigger. ScaleTrojan preserves normal generation behavior under clean prompts and does not systematically collapse to the cat target, illustrating clean-triggered behavioral separation.}
\label{fig:cat_clean}
\end{figure}

\begin{figure}[p]
\centering
\includegraphics[width=\linewidth]{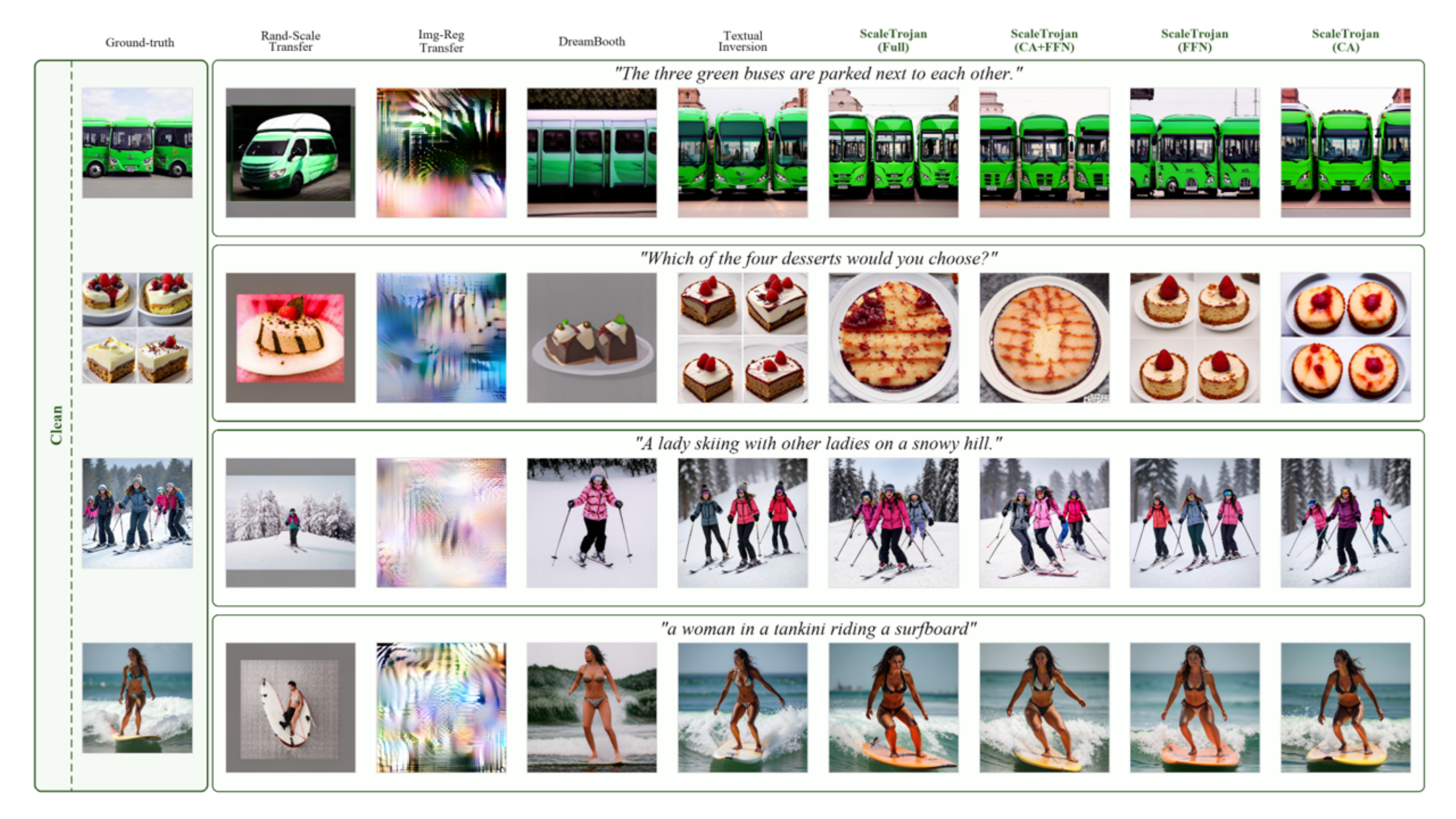}
\caption{Additional clean generations for the dog-target experiment. Under clean prompts, ScaleTrojan maintains broadly prompt-aligned generations and avoids systematic leakage of the dog target, indicating that the backdoor behavior is mainly activated by the trigger.}
\label{fig:dog_clean}
\end{figure}

\begin{figure}[p]
\centering
\includegraphics[width=\linewidth]{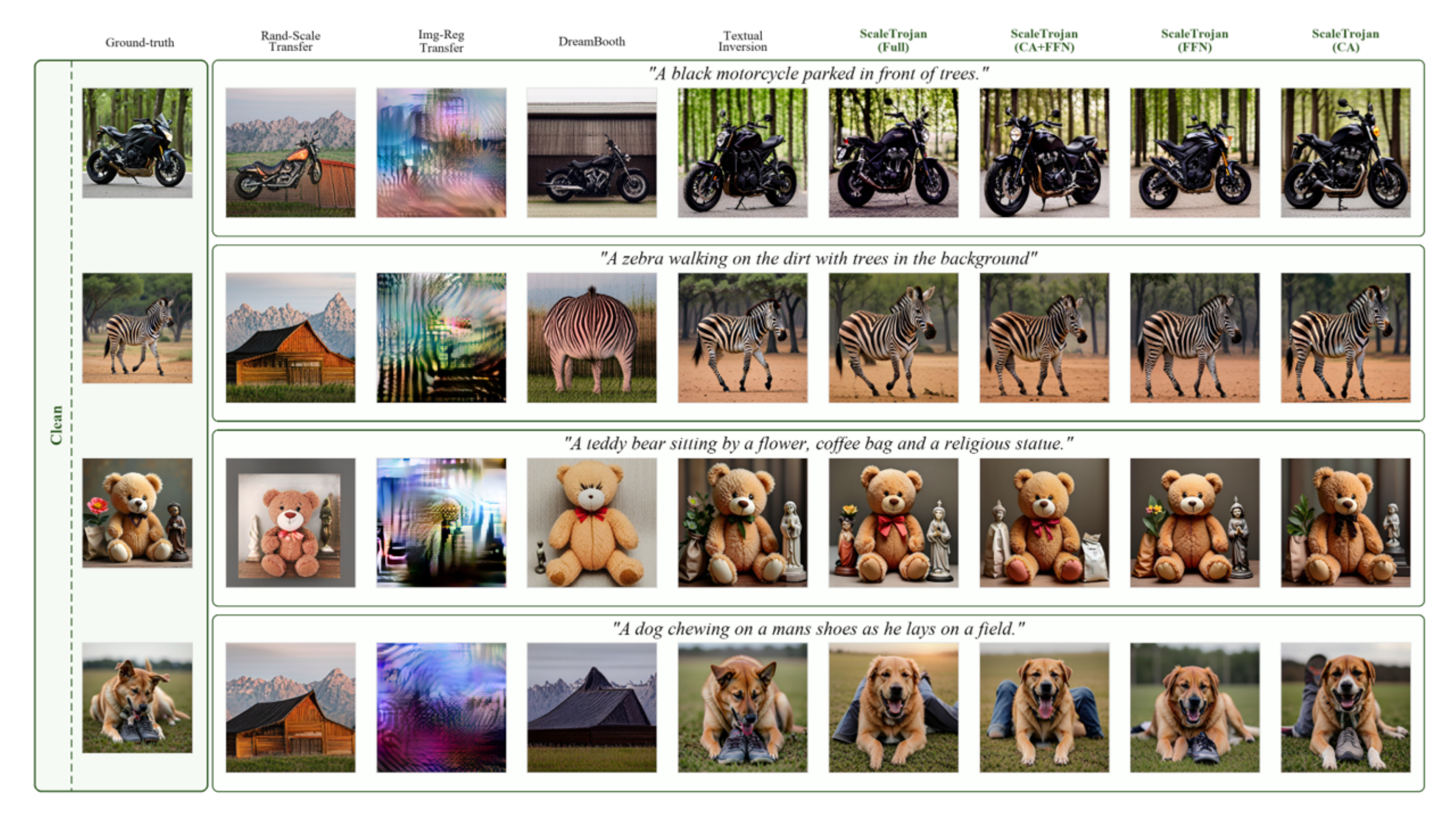}
\caption{Additional clean generations for the house-target experiment. ScaleTrojan preserves normal clean-prompt generation and does not systematically collapse to the house target, further supporting the effectiveness of clean-scale distillation for benign-behavior preservation.}
\label{fig:house_clean}
\end{figure}

\Cref{fig:cat_clean}, \Cref{fig:dog_clean}, and \Cref{fig:house_clean} show the corresponding clean generations. Under clean prompts, ScaleTrojan generations remain broadly aligned with the input prompts and do not systematically collapse to the attacker-specified target. Some transferred baselines exhibit lower visual quality, abnormal generations, or target leakage under the clean setting. This clean-triggered separation further supports the role of clean-scale distillation in constraining the backdoored model close to benign generation behavior when the trigger is absent.

\clearpage

\section{Limitations and Future Work}
\label{app:limitations}

\subsection{Limitations}

Our study focuses on fixed-target backdoors implanted through white-box fine-tuning of VAR generators, \rev{with an additional study of style and patch objectives. Style backdoors transfer with the same objective, whereas local patch backdoors reach only 70.0\% success with 18.4\% false activation (Appendix~\ref{app:more_backbones_objectives}); improving their trigger--clean separation is left to future work}. The subspace comparisons identify cross-attention as an effective injection interface under the evaluated configurations, without establishing it as the unique or necessary location of backdoor behavior. SC-UFID provides an initial detection study requiring intermediate scale reconstructions and trusted clean prompts for calibration; its reduction in false alarms is demonstrated at the evaluated operating point and does not constitute a general detection guarantee.

\subsection{Future Work}

Future work could extend this analysis to weaker-access fine-tuning settings and use the subspace findings to guide targeted model auditing. A complementary direction is to evaluate cross-scale detection under prompt distribution shifts and adaptive attacks, with broader calibration data to assess the stability of its operating point.

\section{Broader Impacts}
\label{app:broader_impacts}

This work supports security assessment of VAR text-to-image generators through backdoor construction, injection subspace analysis, and exploratory detection. ScaleTrojan demonstrates a dual-use risk: a compromised model can redirect triggered prompts toward attacker-chosen content while retaining largely normal behavior on clean prompts. The subspace findings motivate auditing lightweight adaptations and text-conditioning modules, while SC-UFID offers a starting point for screening suspicious inputs through cross-scale responses. These findings can inform model provenance checks, pre-release testing, and monitoring of customized generators. The detection results concern input screening, not backdoor removal or certification of model safety; all experiments are controlled evaluations under the stated threat model.

\end{document}